%% file: main.tex
\pdfoutput=1
\documentclass[letterpaper, 10pt, journal, twoside]{IEEEtran}

\usepackage{amsmath,amssymb,amsfonts,mathtools}

\usepackage{amsthm}
\usepackage{bm}
\usepackage{algorithm}
\usepackage{algpseudocode}
\usepackage{booktabs}
\usepackage{array}
\usepackage{graphicx}
\usepackage{cite}
\usepackage{url}
\usepackage{hyperref}

\usepackage{tikz}
\usetikzlibrary{arrows.meta,positioning,fit,backgrounds}

\ifdefined\IEEEbibitemsep\renewcommand{\IEEEbibitemsep}{0pt plus 0.2pt}\fi
\providecommand{\IEEEPARstart}[2]{#1#2}
\ifdefined\IEEEkeywords\else\newenvironment{IEEEkeywords}{\begin{keywords}}{\end{keywords}}\fi

\definecolor{linkink}{HTML}{174F78}
\hypersetup{
  pdftitle={Counterfactual Recoverability of Frozen Vision-Language-Action Policies under Delayed Language Instructions},
  pdfauthor={Dhruv S. Kushwaha and Zoleikha A. Biron},
  colorlinks=true,
  linkcolor=linkink,
  citecolor=linkink,
  urlcolor=linkink
}

\DeclareMathOperator*{\argmin}{arg\,min}

\newtheorem{proposition}{Proposition}
\newtheorem{corollary}{Corollary}
\newtheorem{remark}{Remark}

\input{tables/paper_numbers.tex}

\renewcommand{\paragraph}[1]{\noindent\textbf{#1}\enspace\ignorespaces}
\def\arxivversion{}
\begin{document}
\bstctlcite{IEEEexample:BSTcontrol}

\title{Counterfactual Recoverability of Frozen Vision-Language-Action Policies under Delayed Language Instructions}

\author{Dhruv~S.~Kushwaha and Zoleikha~A.~Biron%
\thanks{Preprint.}%
\thanks{Dhruv S. Kushwaha is with the Department of Electrical and Computer Engineering, University of Florida, Gainesville, FL 32611 USA (e-mail: \mbox{dhruv.kushwaha@ufl.edu}).}%
\thanks{Zoleikha A. Biron is with the Department of Electrical and Computer Engineering, Clemson University, Clemson, SC 29634 USA (e-mail: \mbox{zabdoll@clemson.edu}).}%
}

\markboth{Preprint}%
{Kushwaha and Biron: Counterfactual Recoverability under Delayed Language}

\maketitle

\begin{abstract}
Lifting a bowl before the operator specifies the destination may clear the path to a cabinet but leave too little time to lower the bowl onto a plate. We study how the choice of motion depends on the frozen vision-language-action (VLA) policy that completes the task. For a given motion and instruction we define counterfactual recoverability as the probability that the policy completes the task by the deadline. To estimate this probability we restore the simulator state after each motion and run the policy separately under each instruction. The robot minimizes the largest loss in success probability relative to the best available motion for each goal. Choosing motions from these rollouts met three prespecified margins for regret, success and completion time on 24 pairs of LIBERO-Goal layouts. On \repStarts{} new starts the success rate of two OpenVLA-OFT checkpoints increased by \repPoints{} percentage points on average when each used its own choices instead of the other's. On \ctScenes{} new bowl scenes a learned predictor reduced regret by \ctLookupMinusHeadForty{} relative to a height lookup at the prespecified deadline of 40 ticks. With both action chunks decoded in advance, the difference was significant only at that deadline. In a separate study, we found no significant gain over a height lookup restricted to holding or lifting when decoding took \batchTwoTicks{} of the 8 available ticks.
\end{abstract}


\section{Introduction}
\label{sec:introduction}

\IEEEPARstart{A}{n} operator asks a robot holding a bowl to ``put it on the \ldots'' and pauses. If a bottle blocks the path to the cabinet and the operator says ``cabinet,'' the robot could use the pause to raise the bowl above the bottle. If the operator says ``plate,'' the same lift may leave too little time to lower the bowl even though the plate remains within reach.

While listening to the operator, the robot can decide when it has enough information to act~\cite{park2026premover,khan2026earlycommit,banerjee2026riap}, revise its plan as words arrive~\cite{abrams2025incremental} or ask for clarification~\cite{ren2023robots,lin2026ask}. However, even when the robot knows the possible destinations and how long it must wait, it still has to choose a motion.

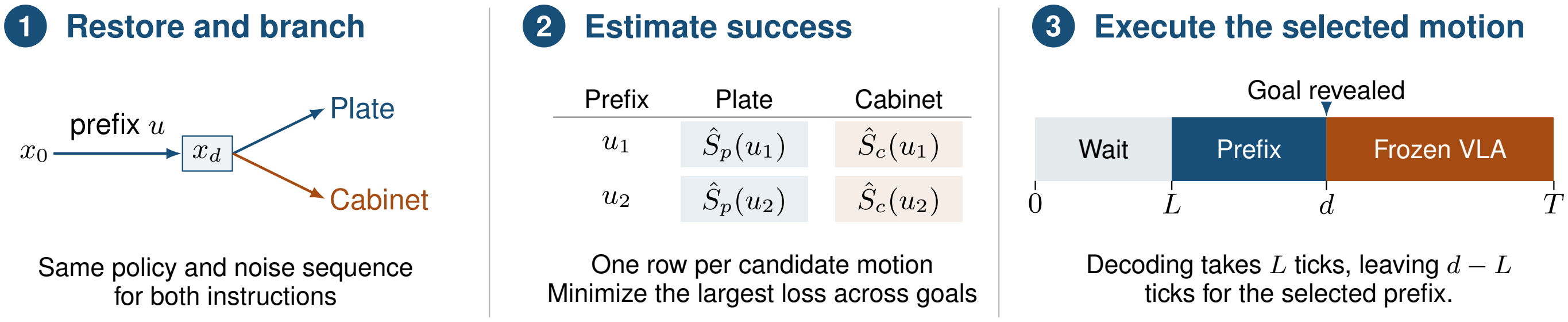
\begin{figure*}[t]
\centering
\resizebox{\textwidth}{!}{\input{figures/pipeline.tex}}
\caption{Choosing a motion before the goal is known. For each prefix, we save the state at tick $d$ and restore it for each goal. The fraction of successful continuations estimates one entry of $S$. At a new start, either independent rollouts or a learned predictor provide the estimates used for selection. We score the selected prefix on separate rollouts.}
\label{fig:pipeline}
\end{figure*}

We ask how the motion during the pause affects the ability of a frozen policy to finish the task after clarification (Figure~\ref{fig:pipeline}). We refer to the initial motion as a prefix and run the same policy after each prefix under each possible instruction. Since some goals are difficult even after the best prefix, the loss for each goal is measured relative to its highest success rate over the prefix library. The largest of these differences is the worst-goal regret of the prefix.

\ifdefined\arxivversion
After comparing rollout selection with fixed motions, we train a predictor on separate scenes to estimate the same probabilities from observations available before the first action.
\fi

The main contributions of this work are as follows:
\begin{enumerate}
    \item We define counterfactual recoverability, bound the regret of transferring a prefix between policies and give a statistical certificate for a prefix chosen in advance (Section~\ref{sec:theory}).
    \item We measure the cost of exchanging prefix choices between policies, first across architectures and then between two OpenVLA-OFT checkpoints on \repStarts{} new starts.
    \item On \ctScenes{} new scenes, we test whether a learned predictor improves on a lookup based on gripper height.
    \item We compare waiting for the policy to decode its actions with lifting the arm during decoding.
\end{enumerate}

\section{Related Work}
\label{sec:related}

\paragraph{Acting during instruction delivery:} Premover~\cite{park2026premover} checks readiness before acting and can begin moving after a grasp if the chunks for different target regions agree on the initial actions. EarlyCommit~\cite{khan2026earlycommit} uses calibrated confidence in the target object, whereas RIAP~\cite{banerjee2026riap} weighs the risk of acting against the cost of waiting. Abrams et al.~\cite{abrams2025incremental} maintain several candidate parses for geometric planning. DeRail~\cite{hong2026derail} handles a change in instruction, whereas CoRe~\cite{zhang2026imagining} realigns execution with an imagined continuation of the current task. Real-time chunking~\cite{black2025realtime} and VLASH~\cite{tang2025vlash} overlap the execution of one chunk with inference of the next~\cite{agouzoul2026understanding}. However, at the first decision there is no previous chunk to execute.\ifdefined\arxivversion{} Human reaching movements can also reflect several possible targets~\cite{gallivan2014three}.\fi{}

\paragraph{Uncertain goals:} KnowNo~\cite{ren2023robots} and Ask-to-Clarify~\cite{lin2026ask} address when to seek clarification. In shared autonomy, a robot can plan under uncertainty about the goal~\cite{javdani2015shared} or blend user input with assistance based on predicted intent~\cite{dragan2013policy}. Deferred decision trajectory optimization preserves dynamically feasible paths to several targets~\cite{elango2025deferred}, whereas relative reachability measures the loss of access to states~\cite{krakovna2019penalizing}. We use minimax regret~\cite{savage1951theory,regan2009regret} to compare how often a given policy can complete each task after an early motion.

\paragraph{Policy evaluation:} VLAs condition actions on images and language~\cite{brohan2023rt2,kim2024openvla}, and several predict action chunks~\cite{black2024pi0,kim2025fine,shukor2025smolvla} as in visuomotor policies~\cite{chi2024diffusion,zhao2023learning}. A VLA may rely on visual shortcuts~\cite{fang2026when} or move even without an instruction~\cite{jang2026vla}. Wormhole~\cite{li2026wormhole} uses optimal transport to select an approach state and moves the robot to that state. Since retrieval performs well on LIBERO~\cite{liu2023libero,grachev2026much}, we use a height lookup as a simple baseline.

For a known goal, a robot can verify action prefixes~\cite{chen2026dynamic} or use value estimates to guide its actions~\cite{nakamoto2024steering,yang2026guided}. Execution monitors detect failures~\cite{gu2025safe} or verify trajectories~\cite{liu2026checkvla}, whereas RESCUE evaluates the effect of interventions by restarting execution from saved states~\cite{ahmedt2026rescue}. Other methods compare predicted continuations~\cite{wen2026forkcast} or imagined milestones~\cite{shin2026back}. Rogers et al.~\cite{rogers2026vlas} estimate recoverability by restarting a policy from a saved state under its original instruction. In contrast, by varying both the prefix and the instruction, we measure what the robot loses when it moves toward one goal and the operator specifies another.

\paragraph{Attainable targets and certification:} The reference for the regret of each goal is its best prefix. A related Lyapunov penalty uses the best admissible model action to set an attainable target~\cite{lyapunovsac2026}. Margins calibrated on model residuals can fail after a policy change~\cite{koopmancbf2026}. Methods for safe reinforcement learning use Lyapunov and barrier functions to guarantee the stability and safety of learned controllers through conditions on the state~\cite{saferlreview2026}, whereas we bound the loss in task success of a chosen prefix with a statistical test. We separate selection from assessment~\cite{angelopoulos2025learn} and use exact binomial intervals~\cite{clopper1934use} to certify a chosen prefix without assuming that the predictor is calibrated.

\section{Decision Model and Estimation Guarantees}
\label{sec:theory}

We define the probability that the policy still completes each goal after an early motion and derive guarantees for selecting a motion from its estimates. Let $h$ denote the observation and action history at tick $0$, $G$ the finite set of possible instructions, $p\in\Delta(G)$ their prior and $U(h)$ a finite set of admissible motions of length $d$. The hold command $u_0$ belongs to $U(h)$ and also pads motions shorter than $d$ ticks. When the goal $g\in G$ is revealed at tick $d$, we clear queued commands and policy caches and start the frozen policy $\pi(\cdot\mid g)$ from a fresh observation. The policy has until tick $T>d$ to satisfy the goal predicate for the required dwell time. The outcome $Y_g$ is one if the policy satisfies this condition and zero otherwise. The rollout continues to $T$ even after a drop or a placement at the wrong destination, so the policy can recover.

\paragraph{Recoverability and regret:} For each prefix $u\in U(h)$ and candidate goal $g\in G$, define counterfactual recoverability as
\begin{equation}
    S_g(h,u) = \mathbb{E}\!\left[Y_g \mid h,\ \mathrm{do}(u),\ g\text{ revealed at }d,\ \pi,\ T\right]
    \label{eq:estimand}
\end{equation}
where the expectation is over all randomness of the closed loop. In our simulator, the OpenVLA policies are deterministic and the initial state is fixed per scene, so this randomness is the actuator noise injected during the prefix and the continuation (SmolVLA also samples its flow noise). Given the matrix $S\in[0,1]^{|U|\times|G|}$, define the attainable reference per goal, avoidable loss, worst-goal regret and minimax value as
\begin{equation}
\begin{aligned}
    B_g &= \max_{v\in U} S_g(h,v), & D_g(u) &= B_g - S_g(h,u), \\
    R(u) &= \max_{g\in G} D_g(u), & \rho^\star &= \min_{u\in U} R(u)
\end{aligned}
\label{eq:regret}
\end{equation}
The reference $B_g$ is the highest success probability over the full library $U$ for the same continuation policy and deadline. We break ties in library order and measure undelayed success on separate rollouts with the instruction given at tick $0$.

\ifdefined\arxivversion
\begin{table}[t]
\centering
\caption{Illustrative matrix (not simulator data) under equal priors ($B=(0.90, 0.55)$). Mean picks Left, maximin picks Right, and minimax regret picks Lift clear (unique in $\bigcap_g A_g(0.15)$).}
\label{tab:illustrative}
\scriptsize
\renewcommand{\arraystretch}{1.10}
\setlength{\tabcolsep}{4.2pt}
\begin{tabular}{lcccc}
\toprule
Candidate $u$ & $S_{\mathrm{left}}$ & $S_{\mathrm{right}}$ & Worst Regret $R(u)$ & Mean Succ. \\
\midrule
Hold & 0.66 & 0.48 & 0.24 & 0.570 \\
Move left & 0.90 & 0.36 & 0.19 & \textbf{0.630} \\
Move right & 0.56 & 0.55 & 0.34 & 0.555 \\
Lift clear & 0.78 & 0.47 & \textbf{0.12} & 0.625 \\
\bottomrule
\end{tabular}
\end{table}
\fi

To see how the choice of criterion affects the selected motion, consider two goals with maximum attainable success probabilities of $0.90$ and $0.55$\ifdefined\arxivversion{} (Table~\ref{tab:illustrative})\fi{}. Moving left gives success probabilities $(0.90,0.36)$ compared with $(0.78,0.47)$ for lifting. With equal priors, the slightly higher mean success of moving left comes at a cost of $0.19$ for the second goal. Lifting costs the first goal $0.12$ and the second $0.08$, so its worst-goal regret is only $0.12$.

In most of the test scenes, the same prefix is best for every goal, and the criteria agree up to ties. Since regret can also be zero when all prefixes fail, we report the mean success rate across goals (macro success) and the success rate with the instruction available at tick $0$.

\ifdefined\arxivversion
\begin{proposition}[Option-preserving tolerance set]
\label{prop:tol}
For tolerance $\tau\in[0,1]$, define $A_g(\tau)=\{u\in U: S_g(h,u)\ge B_g-\tau\}$. A deterministic prefix satisfying $R(u)\le\tau$ exists if and only if $\bigcap_{g\in G} A_g(\tau)\neq\emptyset$. Restricting to a prespecified moving subset $M\subseteq U$, an option-preserving moving prefix exists if and only if $M\cap\bigcap_{g\in G}A_g(\tau)\neq\emptyset$, with all $B_g$ still computed over the full library $U$.
\end{proposition}
\begin{proof}
Both statements restate $\max_{g\in G}(B_g-S_g(h,u))\le\tau$ goal by goal. Restricting $u$ to $M$ does not alter $B_g$\ifdefined\arxivversion{}, and an empty $M$ is reported separately as \texttt{no\_move}\fi{}.
\end{proof}

\begin{proposition}[Regret stability under sup-norm error]
\label{prop:stab}
Let $\hat{S}\in[0,1]^{|U|\times|G|}$ satisfy $\|\hat{S}-S\|_\infty\le\epsilon$, and let $\hat{u}\in\argmin_{u\in U}\hat{R}(u)$ minimize estimated worst-goal regret. Then $R(\hat{u})\le\rho^\star + \min(1, 4\epsilon)$.
\end{proposition}
\begin{proof}
Since maximization is $1$-Lipschitz in the sup norm, $|\hat{B}_g-B_g|\le\epsilon$ for each $g\in G$, giving $|\hat{R}(u)-R(u)|\le 2\epsilon$ for all $u\in U$. For any true minimizer $u^\star$, $R(\hat{u})\le \hat{R}(\hat{u})+2\epsilon \le \hat{R}(u^\star)+2\epsilon \le R(u^\star)+4\epsilon = \rho^\star+4\epsilon$. Since $R\in[0,1]$, excess regret cannot exceed $1$.
\end{proof}

\fi

\ifdefined\arxivversion
\begin{corollary}[Transfer between policies]
\else
\begin{proposition}[Transfer between policies]
\fi
\label{cor:policy_span}
Let $S_A, S_B \in [0,1]^{|U|\times|G|}$ be the recoverability matrices of policies $A$ and $B$ for the same scene and library. For each goal we take the range of $E=S_B-S_A$ across prefixes and define
\begin{equation}
    d_{\mathrm{adv}}(S_A, S_B) = \max_{g \in G}\!\left[\max_{u \in U} E(u,g) - \min_{u \in U} E(u,g)\right]
    \label{eq:d_adv}
\end{equation}
For $u_A^\star \in \argmin_{u \in U} R_A(u)$ we have $R_B(u_A^\star) - \rho_B^\star \le \min(1,\,2\,d_{\mathrm{adv}}) \le \min(1,\,4\|E\|_\infty)$. The range $d_{\mathrm{adv}}$ is invariant to adding a constant $c_g$ to $E(\cdot,g)$ and vanishes if $E(u,g)=c_g$ for all $u,g$.
\ifdefined\arxivversion\end{corollary}\else\end{proposition}\fi
\begin{proof}
Shifting $E(\cdot,g)$ by $c_g$ changes its maximum and minimum equally, so $d_{\mathrm{adv}}$ is unchanged. For $u,v\in U$ and $g\in G$, $S_B(v,g)-S_B(u,g)$ differs from $S_A(v,g)-S_A(u,g)$ by $E(v,g)-E(u,g)$, whose magnitude is at most $d_{\mathrm{adv}}\le 2\|E\|_\infty$. Maximizing over $v$ and $g$ gives $|R_B(u)-R_A(u)|\le d_{\mathrm{adv}}$ for every $u$. Hence, for a minimizer $u_B^\star$ of $R_B$, $R_B(u_A^\star)\le R_A(u_A^\star)+d_{\mathrm{adv}}\le R_A(u_B^\star)+d_{\mathrm{adv}}\le\rho_B^\star+2\,d_{\mathrm{adv}}$.
\end{proof}

\ifdefined\arxivversion
Corollary~\ref{cor:policy_span} assumes a shared prefix library and bounds only relative worst-goal regret: it does not guard against uniform drops in absolute success when both policies fail equally, and as Section~\ref{sec:results} confirms, the average bound exceeds the average transfer cost from the four-suite to the goal-only checkpoint and from OpenVLA-7B to OpenVLA-OFT (\thAOneTwoD{} and \thASevenBTwoD{} against \thAOnePooled{} and \thASevenBPooled{} excess on the same pooled rollouts). If the second smallest regret under $A$ exceeds the minimum by $\Delta_A$, the bound becomes $\min\{1,\max(0,2d_{\mathrm{adv}}-\Delta_A)\}$. Indeed, if the two minimizers differ then $R_A(u_B^\star)\ge R_A(u_A^\star)+\Delta_A$. Thus, $\Delta_A\ge 2d_{\mathrm{adv}}$ suffices for transfer without excess regret.

\begin{remark}[Regret decomposition under compute delay]
\label{rem:delay_decomp}
Extend regret in~\eqref{eq:regret} to any executed $d$-tick prefix $\tilde{u}$ via $R(\tilde{u}) = \max_{g\in G}\max(0, B_g - S_g(h,\tilde{u}))$ with the attainable references $B_g$ fixed over $U$ (clipped at zero for $\tilde{u}\notin U$). Fix the selected prefix $\hat{u}\in U$ and let $L$ be the number of ticks spent waiting for it, capped at $d$. The robot executes $\tilde{u}_L=(\texttt{hold}^L,\hat{u}_{1:d-L})$ so that a delay of $d$ ticks leaves only Hold. Its excess regret over $\rho^\star$ satisfies
\begin{equation}
    R(\tilde{u}_L) - \rho^\star = \big[R(\hat{u}) - \rho^\star\big] + \big[R(\tilde{u}_L) - R(\hat{u})\big]
    \label{eq:delay_decomp}
\end{equation}
The first term isolates zero-delay selection error and the second measures truncation under lag (which can be positive or negative). Zero-delay runs do not determine the truncation term, so computing it requires rolling out the lagged sequence $\tilde{u}_L$ under the same disturbance law.
\end{remark}

\begin{corollary}[Finite-sample Hoeffding radius]
\label{cor:hoeffding}
Freeze $U(h)$ before evaluation and let $K=|U||G|$. With $n$ i.i.d.\ Bernoulli continuation trials per cell (dependence across cells allowed), Hoeffding's inequality and a union bound give $\mathbb{P}\!\left(\|\hat{S}-S\|_\infty \le \sqrt{\log(2K/\delta)/(2n)}\right)\ge 1-\delta$.
\end{corollary}

For $K=8$ and $\delta=0.05$, $n=32$ gives $\epsilon\approx 0.30$ whereas $\epsilon=0.05$ requires $1{,}154$ rollouts per cell. This motivates exact binomial intervals for each scene and paired inference across groups for population comparisons.

\else
By Proposition~\ref{cor:policy_span}, an optimal prefix remains optimal if the change in success probability for each goal is the same for all prefixes, even when absolute success decreases.

\paragraph{Decoding time:} Let $L$ be the decoding and selection delay in ticks capped at $d$. The robot executes $\tilde{u}_L = (\texttt{hold}^L, \hat{u}_{1:d-L})$ instead of its choice $\hat{u}$. We roll out this delayed prefix and score it as $R(\tilde{u}_L) = \max_{g\in G}\max(0, B_g - S_g(h,\tilde{u}_L))$ against the references $B_g$ of the undelayed library. Therefore, its excess over $\rho^\star$ is the selection error without delay plus the change due to truncation.
\fi

\ifdefined\arxivversion
\begin{proposition}[Simultaneous Clopper-Pearson move certification]
\label{prop:cert}
Let $k_{u,g}$ count the successes in $n_{u,g}>0$ i.i.d.\ trials of cell $(u,g)$, with $n_{u,g}$ fixed in advance, and construct two-sided exact Clopper-Pearson intervals $[L_g(u),H_g(u)]$ at per-cell error $\delta/(|U||G|)$~\cite{clopper1934use}. Using the exact zero self-difference $S_g(u)-S_g(u)=0$, define
\begin{equation}
\begin{aligned}
    \ell_g(u) &= \max\!\big(\{0\}\cup\{L_g(v)-H_g(u): v\neq u\}\big), \\
    b_g(u) &= \max\!\big(\{0\}\cup\{H_g(v)-L_g(u): v\neq u\}\big)
\end{aligned}
\label{eq:cert_bounds}
\end{equation}
On the simultaneous coverage event $\bigcap_{u,g}\{S_g(u)\in[L_g(u),H_g(u)]\}$ (probability at least $1-\delta$), $\ell_g(u)\le D_g(u)\le b_g(u)$ and $\max_g\ell_g(u)\le R(u)\le\max_g b_g(u)$ hold for every $u\in U$. For $M=\emptyset$ we report \texttt{no\_move}. For nonempty $M$, if some $u\in M$ has $\max_g b_g(u)\le\tau$, it is certified \texttt{supported} ($R(u)\le\tau$). If every $u\in M$ has some witness $g$ with $\ell_g(u)>\tau$, all moving prefixes are certified \texttt{inadequate} ($R(u)>\tau$). Otherwise, the scene is \texttt{inconclusive}.
\end{proposition}
\begin{proof}
Because $D_g(u)=\max(\{0\}\cup\{S_g(v)-S_g(u):v\neq u\})$, substituting $L_g(v)-H_g(u)\le S_g(v)-S_g(u)\le H_g(v)-L_g(u)$ for every $v\neq u$ yields $\ell_g(u)\le D_g(u)\le b_g(u)$ on the simultaneous event. Taking maxima over $g\in G$ bounds $R(u)$, which establishes both classifications.
\end{proof}

\begin{proposition}[Regret floor from paired branches]
\label{prop:lambda}
Let every branch after prefix $u$ be continued under each $g\in G$ with shared randomness (the same state at tick $d$ and the same continuation noise), and for distinct $g_1,g_2\in G$ let $\Lambda(u;g_1,g_2)$ be the probability that $Y_{g_1}=Y_{g_2}=1$ on the same branch. Then $S_{g_1}(h,u)+S_{g_2}(h,u)\le 1+\Lambda(u;g_1,g_2)$ and
\begin{equation}
    \rho^\star \ge \max_{g_1\neq g_2}\tfrac{1}{2}\big(B_{g_1}+B_{g_2}-1-\max_{u\in U}\Lambda(u;g_1,g_2)\big)
    \label{eq:lambda}
\end{equation}
\end{proposition}
\begin{proof}
For binary outcomes, $Y_{g_1}+Y_{g_2}\le 1+Y_{g_1}Y_{g_2}$ on every branch, and taking expectations gives the first inequality. Since $2R(u)\ge D_{g_1}(u)+D_{g_2}(u)=B_{g_1}+B_{g_2}-S_{g_1}(h,u)-S_{g_2}(h,u)$, the first inequality bounds $R(u)$ from below for every $u$, and minimizing over $u$ gives \eqref{eq:lambda}.
\end{proof}

Independent rollouts per goal identify each $S_g$ but not $\Lambda$, which requires both instructions on the same branch. If a deterministic policy ignores the instruction then sibling continuations coincide under the shared noise. If no single trajectory can satisfy both success criteria by $T$, even at different ticks, then $\Lambda=0$. If each goal is also attainable ($B_{g_1}=B_{g_2}=1$), every prefix has regret at least $0.5$.
\fi

\begin{proposition}[Certificate for one prefix chosen in advance]
\label{prop:locked}
Let $\hat{u}\in U$ be fixed independently of $n$ i.i.d.\ replicates that each run every prefix and goal. For $v\neq\hat{u}$ and $g\in G$, let $W_{v,g}$ count the replicates in which $v$ completes $g$ and $\hat{u}$ does not, and let $\bar{q}_{v,g}$ be its one-sided Clopper-Pearson upper confidence bound with tail probability $\delta$. If $R(\hat{u})>\tau$, then $\mathbb{P}\big(\max_{v,g}\bar{q}_{v,g}\le\tau\big)\le\delta$.
\end{proposition}
\begin{proof}
If $R(\hat{u})>\tau$, some $(v,g)$ has $\tau<S_g(h,v)-S_g(h,\hat{u})\le q$, where $q$ is the probability that $v$ completes $g$ and $\hat{u}$ does not. Since $W_{v,g}$ is binomial with parameters $n$ and $q$, $\bar{q}_{v,g}\le\tau<q$ has probability at most $\delta$, and certifying $\hat{u}$ requires this comparison to pass.
\end{proof}

The test uses the full error budget $\delta$ for each comparison because a single failed comparison prevents certification of the selected prefix. For four prefixes and two goals with no failures at $\tau=0.15$ and $\delta=0.05$, \certMinN{} replicates certify $\hat{u}$ whereas \ifdefined\arxivversion simultaneous certification of all prefixes by Proposition~\ref{prop:cert} requires\else two-sided Bonferroni intervals over the eight success probabilities require\fi{} \certPropThreeN{}. The guarantee applies to each scene separately for $n$ fixed in advance.

To test for excessive regret, we take a lower bound for each $(v,g)$ on the probability that only $v$ succeeds in the pair and subtract an upper bound on the probability that only $\hat{u}$ succeeds. With tail probability $\delta/[2(|U|-1)|G|]$ for each one-sided Clopper-Pearson bound, the union bound allows rejection of $R(\hat{u})\le\tau$ at level $\delta$ if any difference exceeds $\tau$.

\paragraph{Scope of the guarantee:} \ifdefined\arxivversion Propositions~\ref{prop:cert} and~\ref{prop:locked} apply\else Proposition~\ref{prop:locked} applies\fi{} only to a fixed number of fresh rollouts because stopping as soon as a certificate passes can invalidate the error bound $\delta$. Separate rollouts for selection and assessment prevent a choice from being scored on the data that favored it, but the maximum $\max_v\hat S_g(v)$ can still be biased upward.\ifdefined\arxivversion{} Repeated decisions, missing goals and distribution shift lie outside this guarantee.\fi{} For a given policy, deadline and library, the guarantee concerns the fixed simulator state $x_0$ under the specified noise law. It does not extend to a predictor that averages over hidden states consistent with the same observations.

\section{Simulator Rollouts and Prediction}
\label{sec:method}

We estimate these probabilities in simulation by restoring saved states and train a predictor to approximate them before the first action.

\paragraph{Paired rollouts:} Before revealing the goal we save the initial state $x_0$ and the candidate prefixes $U(h_0)$ along with the camera images and proprioception in $h_0$. We restore $x_0$ before executing each prefix for $d$ ticks under a noise sequence shared by all prefixes and goals within the replicate. Each goal branch starts from the same saved simulator and controller state $x_d$ with an empty command queue and a cleared policy cache.\ifdefined\arxivversion{} Algorithm~\ref{alg:collect} gives the procedure.\fi{}

\ifdefined\arxivversion
\begin{algorithm}[t]
\caption{Paired rollouts and predictor training}
\label{alg:collect}
\begin{algorithmic}[1]
\scriptsize
\For{each scene $s$ in split (disjoint layout pairs)}
    \State Reset to $x_0$, save $h_0$ and fix $U(h_0)=\{\texttt{hold}, u_{g_1}, \dots, u_{\mathrm{shared}}\}$.
    \For{phase $\in\{\texttt{selection}, \texttt{assessment}\}$ and replicate $r$}
        \State Sample $(\varepsilon^{\mathrm{pre}}, \varepsilon^{\mathrm{cont}})$ from the (phase, $r$) seed.
        \For{each $u\in U(h_0)$}
            \State Restore $x_0$, run $u+\varepsilon^{\mathrm{pre}}$ for $d$ ticks and save $x_d$.
            \For{each $g\in G$}
                \State Clear the queue and cache after restoring $x_d$.
                \State Run $\pi(\cdot\mid g)$ with $\varepsilon^{\mathrm{cont}}$ to $T$.
                \State Save $(Y_g, t_{\mathrm{succ}}, t_{\mathrm{end}}, \text{wrong\_goal})$.
            \EndFor
        \EndFor
    \EndFor
\EndFor
\State Extract features before motion and fit the head on \texttt{train} \texttt{selection} counts across $T_q\in\{36,40,44,48,52\}$ using~\eqref{eq:bce}. Select the model on \texttt{val}.
\end{algorithmic}
\end{algorithm}
\fi

\paragraph{Predictor inputs:} The predictor uses the two camera images (\texttt{agentview} and wrist) and 8-D proprioception together with the goal texts $G$, the $d\times 7$ candidate prefixes and the times $(d,T)$. The extractor reads the observation saved at tick $0$ and rejects fields outside the input specification, including simulator state and rollout outcomes.

Before the first action, we obtain the projected patch tokens of the frozen OpenVLA-OFT backbone~\cite{kim2025fine} with a neutral prompt. The predictor uses the mean of these tokens for each camera along with both raw and normalized proprioception. For each goal the full predictor also uses the prompt tokens, final action query states and first chunk $\hat{a}^{(g)}\in\mathbb{R}^{d\times 7}$, whereas the No-Goal head omits them.

\paragraph{Learned predictors:} Before scaling each block by $1/\sqrt{\text{dim}}$, we normalize visual and language vectors to unit length and standardize the remaining inputs using \texttt{train} statistics. The main predictor (\texttt{RecoverabilityMLP}) combines a temporal convolution of the prefix with image and proprioceptive features and information about the goal, chunk alignment and deadline. We refer to this predictor as the head, which is a two-layer network with LayerNorm and GELU\ifdefined\arxivversion{} (see Appendix~A for layer dimensions)\fi{}.

To avoid the \batchTwoTicks{} ticks needed for decoding, \texttt{FastSpatialHead} runs the vision encoders and bypasses the language model. It pools projected patch tokens into a $4{\times}4$ grid with 2D coordinates for each camera and uses raw token embeddings for each goal. It combines these tokens with proprioception, the candidate prefix and the deadline through multi-head cross-attention, and the complete predictor takes \fastHeldTotalMs{}\,ms (\fastHeldTicks{}\,tick at 20\,Hz).

Using \texttt{train} \texttt{selection} counts $(k_c,n_c)$ across cells $c=(s,u,g,T_q)$, both heads minimize the masked binomial cross-entropy over $\mathcal{V}=\{c: n_c>0\}$:
\begin{equation}
\begin{aligned}
    \mathcal{L}(\theta) = \frac{1}{|\mathcal{V}|}\sum_{c\in\mathcal{V}} -\Big[&\frac{k_c}{n_c}\log\sigma(z_c) \\
    &+ \Big(1-\frac{k_c}{n_c}\Big)\log\big(1-\sigma(z_c)\big)\Big]
\end{aligned}
    \label{eq:bce}
\end{equation}
For \texttt{FastSpatialHead}, \ifdefined\arxivversion Corollary\else Proposition\fi~\ref{cor:policy_span} motivates adding a paired within-$(s,g,T_q)$ MSE loss on prefix differences $\lambda\operatorname{MSE}(\sigma(z_{u,g})-\sigma(z_{v,g}), \bar{Y}_{u,g}-\bar{Y}_{v,g})$ with $\lambda=0.5$.\ifdefined\arxivversion{} For $d'\neq d$, we resample action prefixes while scaling displacements by $d'/d$.\fi{} We average predictions over three training seeds.

\section{Simulation Design, Cohorts and Baselines}
\label{sec:setup}

\paragraph{Simulation and replay:} We use LIBERO~\cite{liu2023libero} with MuJoCo~2.3.7~\cite{todorov2012mujoco} and robosuite~1.4.1~\cite{zhu2020robosuite} under \texttt{OSC\_POSE} control at 20\,Hz. The controller applies incremental pose commands and closes the gripper at $+1$ or opens it at $-1$. The frozen OpenVLA-OFT policy~\cite{kim2025fine} (\texttt{moojink/openvla-7b-oft-finetuned-}\allowbreak\texttt{libero-spatial-object-goal-10}) uses \texttt{bfloat16} and a chunk length of 8.

The initial replay check passed with 25 active contacts even though the original restore omitted the previous actuator command. Since contact can amplify the resulting difference, we repeated the gate and \texttt{test} with the command restored and the same scenes and noise. Small rendering differences changed the decoded actions in one gate scene, but the gate also passed after excluding the corresponding layout pair. At $T=52$, \gxFlips{} of \gxBranches{} gate outcomes and \fixFlips{} of \fixBranches{} test outcomes changed. Test regret changed from \testFullReg{} to \fixHeadReg{} for the head and from \testHoldReg{} to \fixHoldReg{} for Hold. Table~\ref{tab:test_main} reports the original test, on which all baselines were scored. The repeated gate, the held-bowl delay study, the new bowl scenes and the replication use the corrected restore.

\paragraph{Choice of destination:} We evaluate destination choice on \texttt{libero\_goal} scenes where the Panda gripper holds \texttt{akita\_black\_bowl\_1} above the table and the clarified goal is \texttt{plate} or \texttt{cabinet}\ifdefined\arxivversion{} (``put the bowl on the plate'' or ``put the bowl on top of the cabinet'')\fi{}. The read-only BDDL predicates require a 3-tick dwell within $T=52$ ticks ($2.6$\,s). Both scenes in a matched pair share the same base LIBERO state. The \texttt{low\_obstructed} layout places \texttt{wine\_bottle\_1} along the cabinet approach with the bowl low ($z_0\approx 0.92$\,m). The \texttt{high\_open} layout moves the bottle aside with the bowl higher ($z_0\approx 1.05$\,m). All splits share this scene family, and pairs differ by object jitter of about 3\,cm. Within a regime the commanded bottle position and bowl height are fixed\ifdefined\arxivversion{} (in \texttt{high\_open}, the wine rack pushes the bottle 7 to 10\,cm aside while the scene settles)\fi{}. Thus, obstruction and height are confounded, and gripper height alone identifies the regime before the first action. Section~\ref{sec:results} separates the two factors with factorial layouts. We add Gaussian actuator noise at each tick ($\sigma_{\mathrm{trans}}=0.03$, $\sigma_{\mathrm{rot}}=0.02$ in normalized action units, gripper untouched).

\ifdefined\arxivversion
\begin{table}[t]
\centering
\caption{Disjoint splits on LIBERO-Goal with frozen OpenVLA-OFT (Screened: scenes passing the bowl height check at reset. Comp.: tick-0 explicit-goal macro competence at $T=52$).}
\label{tab:cohorts}
\scriptsize
\renewcommand{\arraystretch}{1.10}
\setlength{\tabcolsep}{2.8pt}
\resizebox{\columnwidth}{!}{\input{tables/tab_cohorts_inner.tex}}
\end{table}

\paragraph{Training and validation:} The seven original splits contain \totalRealBranches{} branches across 116 pairs of layouts (Table~\ref{tab:cohorts}). All 232 scenes passed the bowl height check at reset before entering the studies listed in Table~\ref{tab:studies}. Three \texttt{high\_open} scenes in \texttt{pilot} ($N=12$ pairs with prelude \texttt{v1}) passed the check but completed neither goal from tick $0$. The revised prelude \texttt{v2} gave tick-0 competence between \valCompMacro{} and \dTwelveCompMacro{} on all later splits. The pilot remained unchanged.
\else
\paragraph{Training and validation:} The training set contains 72 scenes and the validation set contains 24 with no layout pair shared across splits (Table~\ref{tab:studies}). With the instruction available at tick $0$ the policy achieved \testCompMacro{} macro success on \texttt{test} at $T=52$.
\fi{}
For each width and learning rate, we used three seeds and five selection rollouts per training cell. Validation used four selection rollouts per cell. Before collecting \texttt{test}, we selected the model with the lowest validation negative log likelihood and checked its hashes before scoring. For the follow-up studies on new episodes, we fixed sample sizes, primary contrasts and the stopping rule for lifting during decoding before collection.

\begin{table}[t]
\centering
\caption{Study design. The comparison between two OpenVLA-OFT checkpoints and the study of SmolVLA use native LIBERO-Goal starts. The other studies begin with the robot holding the bowl.}
\label{tab:studies}
\footnotesize
\renewcommand{\arraystretch}{1.07}
\setlength{\tabcolsep}{2.8pt}
\input{tables/tab_studies_inner.tex}
\end{table}

\paragraph{Timing:} The deadline $T$ counts simulator ticks and excludes inference after clarification. Unless stated otherwise, the robot knows the candidate goals \batchTwoMs{}\,ms in advance and the scene remains stationary while the policy decodes both chunks before tick $0$. To simulate goals arriving at tick $0$ we hold the arm for the measured decoding time and truncate the stored motion to fit the remaining ticks.

\paragraph{Candidate motions and baselines:} The controller issues \texttt{hold} ($[0,0,0,0,0,0,+1]$) directly, whereas the policy supplies the \texttt{explicit\_plate} and \texttt{explicit\_cabinet} chunks. The fourth prefix (\texttt{shared\_lift}) applies a normalized vertical command of $+0.60$ with the gripper closed to raise the bowl about 5.6\,cm over $d=8$ ticks.

The head\ifdefined\arxivversion{} (Learned Minimax)\fi{} selects the prefix that minimizes worst-goal regret on its predicted matrix $\hat{S}$. We compare its choices with those of Hold, Always Shared and Commit Max-Prior as well as the following rules. Action Agreement uses the weighted mean squared error in translation, rotation and gripper commands relative to the explicit-goal chunks\ifdefined\arxivversion{} with weights $(1,1,0.5)$\fi{}. The 3D Geometry baseline uses privileged 3D object poses and obstacle boxes to minimize the largest increase in estimated path length across goals without modeling arm kinematics.\ifdefined\arxivversion{} Posterior Mean, Maximin and Single-Goal Critic use the same predicted matrix.\fi{} The height lookup fits one prefix per gripper height class on \texttt{train}, whereas rollout selection\ifdefined\arxivversion{} (Oracle Minimax)\fi{} minimizes regret on independent \texttt{selection} rollouts. For all methods, the reported regret is the average of the worst-goal regrets computed separately for each scene.

\paragraph{Statistical inference:} To account for the dependence between the two scenes in a pair, the gate analysis resamples matched layout pairs $5{,}000$ times and uses Bonferroni 98.33\% intervals for three contrasts (familywise $\alpha=0.05$).\ifdefined\arxivversion{} We also compute two-stage 95\% intervals by resampling layout pairs and assessment replicates.\fi{} Each follow-up test has one primary contrast and uses paired 95\% bootstrap intervals with $10{,}000$ resamples of the \ctLayouts{} layouts (height comparison) or the \repStarts{} starts (policy swap).

\paragraph{Policy swap:} For a given start let $u_A$ and $u_B$ denote the prefixes selected from rollouts of policies $A$ and $B$. Write $\Delta(u)$ for the macro success of $A$ minus that of $B$ after $u$. Using independent assessment rollouts we estimate the mean gain from letting each policy use its own choice instead of exchanging choices. This gain equals $[\Delta(u_A)-\Delta(u_B)]/2$, so a constant difference cancels even if neither prefix is optimal.

\section{Experimental Results}
\label{sec:results}

\paragraph{Oracle pilot and confirmatory gate:} On the 12-pair \texttt{pilot} ($3{,}072$ branches), Oracle Minimax reached regret \pilotOracleReg{} versus \pilotSharedReg{} for Always Shared, \pilotGeomReg{} for 3D Geometry and \pilotHoldReg{} for Hold. However, the Bonferroni interval for the regret gain against 3D Geometry (\pilotGainEst{} \pilotGainCI{}) spanned the $0.05$ margin (\texttt{inconclusive}). Therefore, we sized a fresh \texttt{decision} cohort at $N=24$ disjoint pairs ($4{,}608$ branches) against Always Shared. Collected with the corrected restore, Oracle Minimax reaches \gxOracleReg{} regret and \gxOracleMac{} macro success on \texttt{decision}, versus \gxSharedReg{} regret for Always Shared and \gxHoldReg{} for Hold. It clears all three Bonferroni 98.33\% margins: regret gain \gxGain{} ($>0.05$), macro-success loss \gxLoss{} ($<0.03$) and time gain over Hold \gxTime{} ticks ($>0$). The first collection authorized head training with estimates of \decGainEst{} \decGainCI{}, \decLossEst{} \decLossCI{} and \decTimeEst{} \decTimeCI{}. In it, secondary contrasts against Hold, 3D Geometry (\decGeomReg{} regret), Commit Max-Prior and Action Agreement also passed.

\begin{figure}[t]
\centering
\includegraphics[width=\columnwidth]{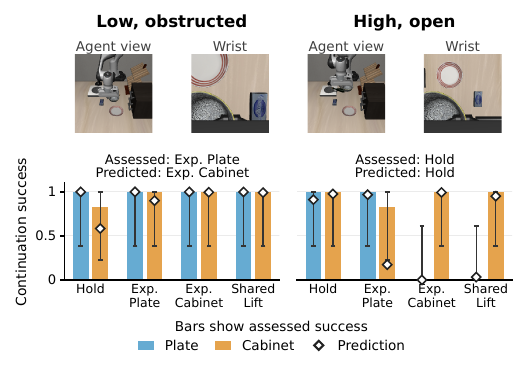}
\caption{One test pair with OpenVLA-OFT. The images show the scene and wrist views before the first action. Bars give success rates for six assessment rollouts per goal and prefix with 95\% Clopper-Pearson intervals. Diamonds give the mean prediction over three seeds. Raising the bowl clears the bottle on the left but prevents placement on the plate on the right.}
\label{fig:matched}
\end{figure}

\paragraph{Effect of the lift:} In \texttt{low\_obstructed} (Figure~\ref{fig:matched}), holding the pose leaves the bowl behind the bottle, so OpenVLA-OFT often times out on \texttt{cabinet} (Hold regret \decHoldRegLow{} on \texttt{decision} and \testHoldRegLow{} on \texttt{test}). Shared Lift clears the obstacle and succeeds on both goals. In \texttt{high\_open}, where the bowl starts higher, the path to \texttt{plate} remains short after Shared Lift, but OpenVLA-OFT fails to descend (Always Shared regret \decSharedRegHigh{} on \texttt{decision} and \testSharedRegHigh{} on \texttt{test}). 3D Geometry tracks only geometric path length (regret \testGeomRegThree{} on \texttt{test}) and does not capture this failure of the policy.

\begin{table*}[t]
\centering
\caption{Held-out \texttt{test} results ($N=20$ pairs, 40 scenes, 3,840 branches, $d=8$, $T=52$). Learned rows: three-seed ensemble. Wrong Goal: fraction of rollouts satisfying another candidate's predicate. Hold: share of Hold picks. Primary: gate comparator. Contrasts: Bonferroni 98.33\% cluster (three metrics per comparator) and two-stage 95\% intervals ($n_{\mathrm{boot}}=5{,}000$, positive favors Learned Minimax).}
\label{tab:test_main}
\scriptsize
\renewcommand{\arraystretch}{1.06}
\setlength{\tabcolsep}{3.8pt}
\resizebox{\textwidth}{!}{\input{tables/tab_main_inner.tex}}
\end{table*}

\begin{figure*}[t]
\centering
\includegraphics[width=0.64\textwidth]{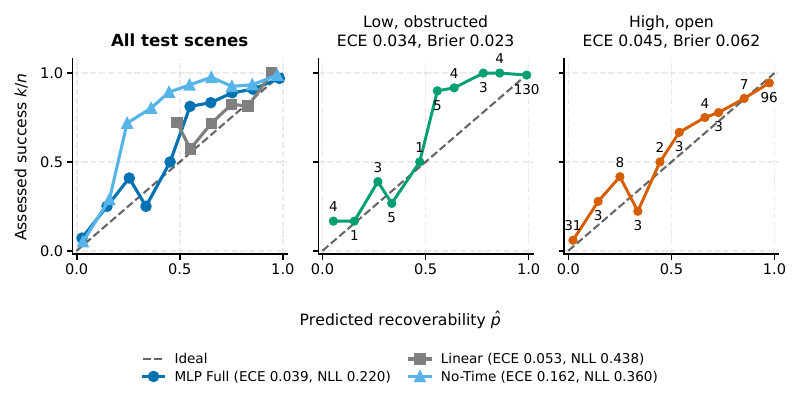}
\caption{Calibration of the three-seed ensemble's predictions on \texttt{test} (40 scenes, 320 cells). Left: MLP Full against Linear and No-Time. Center and right: MLP Full by regime with per-bin counts.}
\label{fig:calibration}
\end{figure*}

\paragraph{Held-out confirmatory test:} The locked ensemble achieved \valFullReg{} regret and \valFullMac{} macro success on \texttt{val}. Its negative log likelihood (NLL) was \valFullNLL{} with a Brier score of \valFullBrier{} and rank accuracy of \valFullRank{}. On the untouched \texttt{test} split (Table~\ref{tab:test_main}), Learned Minimax reaches \testFullReg{} worst-goal regret and \testFullMac{} macro success without placing the bowl at the wrong goal. The mean capped time is \testFullTime{}\,ticks or \testTimeHoldBonf{}\,ticks less than Hold. Regret does not differ significantly from Oracle Minimax (\testOracleReg{} with contrast \testGainOracleBonf{}). Individual seeds average \testSeedReg{} $\pm$ \testSeedRegSD{} regret. Both intervals exclude zero for the gains over Always Shared (\testGainSharedBonf{}) and Hold (\testGainHoldBonf{}) as well as for the gains over 3D Geometry (\testGainGeomBonf{}), Commit Max-Prior and Action Agreement. Figure~\ref{fig:calibration} shows calibration across regimes. Test NLL is \testFullNLL{} and the Brier score is \testFullBrier{} with an expected calibration error (ECE) of \testFullECE{} and rank accuracy of \testFullRank{}.

\begin{table}[t]
\centering
\caption{Selector inputs and timing with the same reference library $U$. Learned Minimax lists sequential decoding and head scoring per scene (head batch size 40). The spatial head needs precomputed chunks to score all four prefixes and uses only Hold and Shared Lift when no chunks are available. The oracle time scales collection time to 48 branches.}
\label{tab:compute}
\scriptsize
\renewcommand{\arraystretch}{1.06}
\setlength{\tabcolsep}{2.4pt}
\resizebox{\columnwidth}{!}{\input{tables/tab_compute_inner.tex}}
\end{table}

\begin{table}[t]
\centering
\caption{Regret on the original 40 test scenes with the corrected restore. Decoding one or two chunks takes four or seven ticks, respectively. The last group uses only Hold and Shared Lift.}
\label{tab:policy_delay}
\scriptsize
\renewcommand{\arraystretch}{1.06}
\setlength{\tabcolsep}{3.0pt}
\input{tables/tab_policy_delay_inner.tex}
\end{table}

\paragraph{Compute delay (exploratory):} The median time to decode both goal chunks on an RTX~4000~Ada is \batchTwoMs{}\,ms in one batch (\batchTwoTicks{} of the $d=8$ prefix ticks) and for one chunk it is \oneChunkMs{}\,ms (\oneChunkTicks{} ticks). Decoding both in sequence takes \seqTwoMs{}\,ms, which leaves no moving tick and reduces to Hold. Executing the delayed choice ($\texttt{hold}^L + u_{1:d-L}$) raises the regret of the head by \delayCostLo{} to \delayCostHi{} (Table~\ref{tab:policy_delay}). At $T=48$, lag truncation accounts for \thBFortyEightTruncShare{} of its excess regret (\thBFortyEightTrunc{} of \thBFortyEightExcess{} over the in-sample $\rho^\star$) and selection error for the remainder (\thBFortyEightSelErr{}, Remark~\ref{rem:delay_decomp}). The delayed head beats Hold at $T\in\{36,48,52\}$ (\delayHoldMinusHeadFortyEight{} at $T=48$) and is not significantly different at $T\in\{40,44\}$. The actions used to select the motion came from sequential decoding and differed from the batched actions by at most \batchMaxDiff{} (\texttt{bfloat16} rounding). The No-Goal head takes \visionMs{}\,ms ($L=1$) and is significantly worse than the height lookup only at $T=44$ (\delayLookMinusNoGoalFortyFour{}), but both pick VLA chunks without being charged for their decoding. Since the No-Goal head scores both chunks, including their decoding time changes its regret at $T=48$ to \delayChgNoGoalFortyEight{}. The height lookup decides before decoding and is charged only for its chosen chunk (\delayChgLutFortyEight{} at $T=48$). Restricted to the VLA-free Hold and Shared Lift, it needs no VLA call and reaches \delayKinTwoLutFortyEight{}. With the simulated delay, no learned selector significantly outperforms this lookup at any deadline. The lookup has the lowest mean regret at $T\ge 44$. At $T=36$, however, the lookup that waits for its chosen chunk is better (by \delayKinTwoVsChgLutThirtySix{}).

\paragraph{One-tick spatial head (exploratory):} On the same two VLA-free prefixes, \texttt{FastSpatialHead} reaches \fastHeldRegFortyEight{} at $T=48$ (\fastHeldMacroFortyEight{} success). It beats Hold at every deadline and the delayed head at $T\in\{36,44,48,52\}$ (\fastVsHoldFortyEight{} and \fastVsFullFortyEight{} at $T=48$), but it is worse than the VLA-free lookup at $T\in\{44,48\}$ (\fastVsKinLutFortyFour{} at $T=44$, lookup minus head) and not significantly different elsewhere. Over all four prefixes at $L=1$, without charging the decoding of the two chunks, it is worse than the four-prefix lookup at $T=36$ and $T=44$ (\fastFourVsLutThirtySix{} and \fastFourVsLutFortyFour{}) and not significantly different at the other deadlines.

\paragraph{Decoding time on unused scenes:} We use height rules fitted on \texttt{val} to determine when a chunk is worth its decoding time (Table~\ref{tab:scenes}). Decoding one chunk with its time charged lowers regret from \ctFreeThirtySix{} to \ctChargedThirtySix{} at $T=36$ and from \ctFreeForty{} to \ctChargedForty{} at $T=40$, but not at later deadlines.

\paragraph{Motion during decoding:} We replaced the \oneChunkTicks{} hold ticks by Shared Lift, continued with the decoded chunk either from its start or from the matching tick, and let a height rule choose among the delayed prefixes. On \dmScenes{} \texttt{val} scenes with new replicates, the better of the two rules lowers mean regret over $T\in\{36,40,44\}$ from \dmChargedReg{} to \dmLiftReg{}. This gain of \dmGain{} fell below the prespecified margin of \dmMargin{}. Therefore, we stopped before testing on new scenes.

\paragraph{Steering after the reveal (exploratory):} To test whether steering makes the earlier motion irrelevant, we apply the fixed-weight variant of DeRail~\cite{hong2026derail}: each chunk moves away from the other goal's chunk by $0.2$ times their difference (weight chosen on \texttt{val}, no inference time charged). Both arms share \texttt{test} snapshots and noise (\steerArmBranches{} branches each). At $T=52$, steering lowers the regret of Hold from \steerHold{} to \steerHoldSt{} (\steerHoldGain{}), yet steered Hold stays \steerPrimary{} above the head's unsteered picks (\steerHead{}) and above them at every deadline. Steering also lowers the regret of these picks to \steerHeadSt{} (\steerHeadGain{}). The advantage of the picks comes from \texttt{low\_obstructed} (\steerHeadLow{} against \steerHoldStLow{} for steered Hold). In \texttt{high\_open}, where the head almost always holds, steered Hold has the lower regret (\steerHoldStHigh{} against \steerHeadHigh{}). At $T=36$, steering both arms reduces the gain of the picks over Hold from \steerValueThirtySix{} to \steerValueStThirtySix{}. The first unpaired study stopped before any \texttt{test} rollout because an unsteered rerun changed \steerFlips{} of \steerBranches{} \texttt{val} outcomes, all near the deadline, against a limit of 2\%. The paired protocol was fixed before any steered \texttt{test} rollout, and its unsteered arm changed \steerRerunFlips{} of \steerArmBranches{} stored outcomes. We tested only the fixed-weight rule with one weight.

\begin{figure*}[t]
\centering
\includegraphics[width=0.72\textwidth]{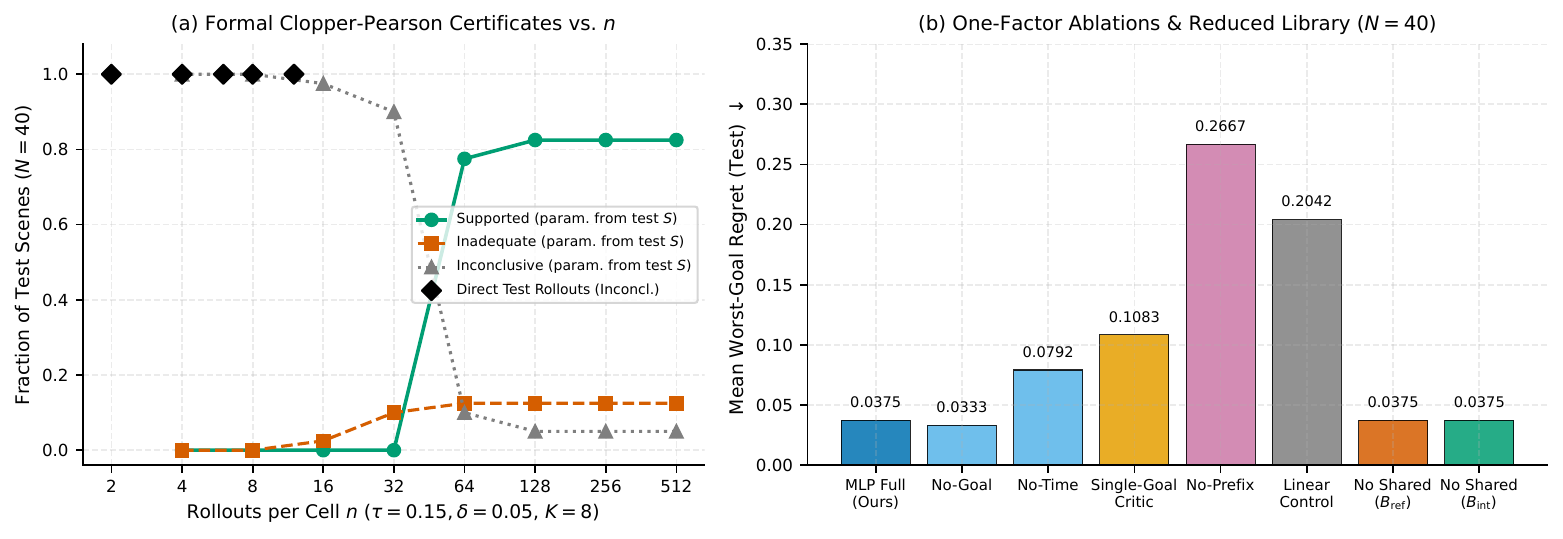}
\caption{(a) Simultaneous Clopper-Pearson certificate status ($\tau=0.15, \delta=0.05, K=8$) on \texttt{test} ($N=40$) against budget $n$: direct rollouts ($n\le 12$, diamonds) stay 100\% \texttt{inconclusive}, whereas parametric draws reach 77.5\% \texttt{supported} by $n=64$. (b) Held-out \texttt{test} regret across ablations.}
\label{fig:certs_ablations}
\end{figure*}

\paragraph{Aggregation rules and one-factor ablations:} On the same ensemble matrix, Learned Minimax and Posterior Mean both reach \testFullReg{} regret, while Maximin reaches \testMaximinReg{} (different picks in \testMaximinDiffPicks{} of 40 scenes). Single-Goal Critic reaches \testSingleReg{} through irreversible moves (Bonferroni interval includes zero). Linear Control has higher regret (\testLinNLL{} NLL, \testLinReg{} regret) because Shared Lift reverses sign on \texttt{plate} across heights. Removing candidate prefixes drops rank accuracy to chance (\testNoPrefRank{}, regret \testNoPrefReg{}). Removing goal embeddings lowers rank accuracy to \testNoGoalRank{} but keeps regret at \testNoGoalReg{}, while removing time raises ECE to \testNoTimeECE{} and regret to \testNoTimeReg{} (Table~\ref{tab:ablations} and Figure~\ref{fig:certs_ablations}b).

\begin{table*}[t]
\centering
\caption{Held-out \texttt{test} one-factor ablations, zero-shot paraphrase and delay ($d=12$) transfer, reduced library ($B_{\mathrm{ref}}$/$B_{\mathrm{int}}$) and omitted-goal stress tests. Every row uses the ensemble of three seeds.}
\label{tab:ablations}
\scriptsize
\renewcommand{\arraystretch}{1.06}
\setlength{\tabcolsep}{5.2pt}
\input{tables/tab_ablations_inner.tex}
\end{table*}

\paragraph{Reduced libraries and omitted goals:} Dropping \texttt{shared\_lift} keeps \testRedBref{} regret (\testRedMac{} macro success) because an explicit prefix clears the bottle in \texttt{low\_obstructed}. Omitting \texttt{cabinet} from selection with both goals equiprobable at reveal keeps recall at \testOmitCabRecall{} (regret \testOmitCabReg{}), whereas omitting \texttt{plate} drops recall to \testOmitPltRecall{} (regret \testOmitPltReg{}) from unsafe lifts in \texttt{high\_open}.

\begin{figure*}[t]
\centering
\includegraphics[width=0.76\textwidth]{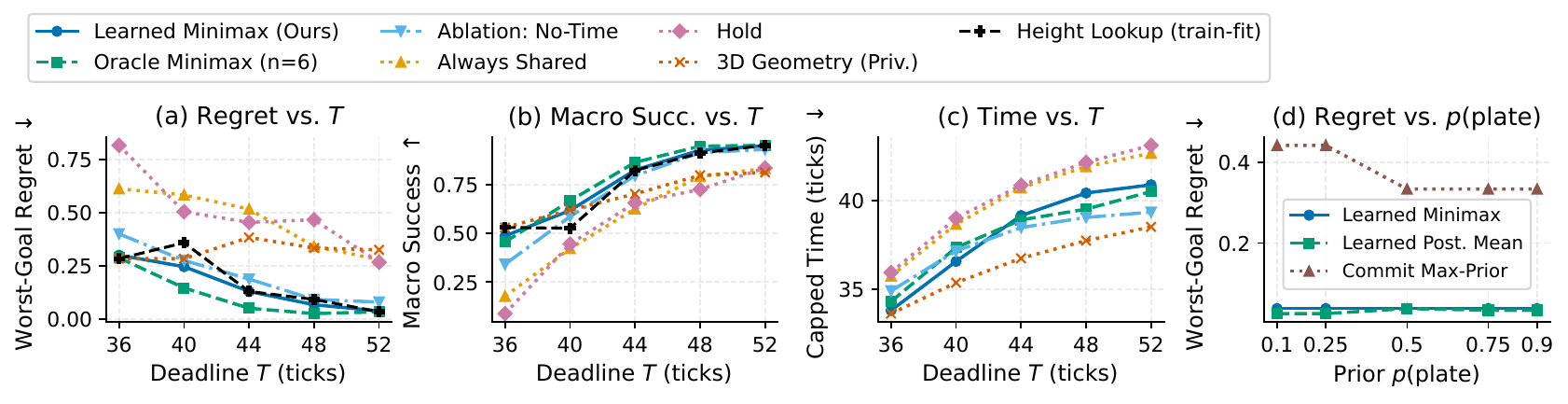}
\caption{Deadline and prior sensitivity on \texttt{test} ($N=40$, three-seed ensemble). (a) to (c) Regret, macro success and capped time across $T\in\{36,\dots,52\}$. Learned Minimax($T$) improves on No-Time at every deadline and tracks Oracle Minimax for $T\ge 44$. (d) Across priors $p(\texttt{plate})\in[0.10,0.90]$, minimax regret stays constant while Commit Max-Prior incurs \skewCommitRange{}.}
\label{fig:deadlines}
\end{figure*}

\paragraph{Deadlines, skewed priors and height lookup:} Sweeping $T\in\{36,\dots,52\}$ (Figure~\ref{fig:deadlines}a to c) shows Hold (\dlHoldTight{}) and Always Shared (\dlSharedTight{}) failing frequently at tight deadlines ($T\le 44$). Under skewed priors (Figure~\ref{fig:deadlines}d), Learned Minimax stays at \skewMinimax{} while Posterior Mean reaches \skewPostRange{}. Because pre-action gripper height separates the two regimes, a two-class lookup fitted on \texttt{train} ($\hat{z}_{\mathrm{thr}}=\lookupThreshold{}$\,m) reaches \lookupRegFiftyTwo{} regret at $T=52$ (diff \lookupDiffFiftyTwo{}) and is not significantly different from the head at four of five deadlines, losing only at $T=40$ (\lookupDiffForty{}).

\begin{table}[t]
\centering
\caption{Regret on \ctScenes{} new scenes (\ctLayouts{} layouts, \ctBranches{} branches). Only the lookup minus head contrast at $T=40$ was prespecified. The last two rows use a separate comparison on eight assessment rollouts per cell.}
\label{tab:scenes}
\scriptsize
\renewcommand{\arraystretch}{1.06}
\setlength{\tabcolsep}{4pt}
\input{tables/tab_scenes_inner.tex}
\end{table}

\begin{figure*}[t]
\centering
\includegraphics[width=0.97\textwidth]{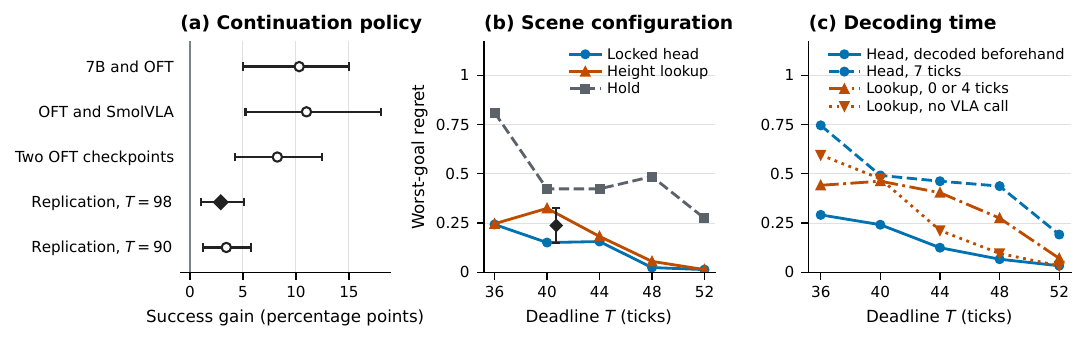}
\caption{(a) Mean success gain from selecting prefixes with the policy that completes the task, relative to exchanging choices (95\% intervals). (b) Regret on \ctScenes{} new bowl scenes with both chunks available in advance. (c) Regret on the original test scenes when decoding takes part of the eight ticks. Filled diamonds mark the two prespecified comparisons. Panels (b) and (c) use different scenes.}
\label{fig:findings}
\end{figure*}

\paragraph{Height lookup on new scenes:} Since the head and the lookup were fixed before collection, all 12 rollouts per cell could be pooled to score both rules on \ctScenes{} new scenes (Table~\ref{tab:scenes} and Figure~\ref{fig:findings}b). At the prespecified deadline $T=40$, the lookup had \ctLookupMinusHeadForty{} more regret than the head. Macro success was \ctLookupMacForty{} for the lookup and \ctHeadMacForty{} for the head. The head improved on Hold at all five deadlines, but its advantage over the height lookup was significant only at the prespecified deadline.

A separate comparison fits one prefix per height class on the same eight assessment rollouts per cell used for scoring. Rollout selection chooses a prefix for each scene using four independent rollouts per cell. Even with the advantage of hindsight, the table exceeded the regret of rollout selection by \ctTableMinusRolloutForty{} at $T=40$ and \ctTableMinusRolloutFortyFour{} at $T=44$. This comparison concerns two height classes and leaves open how well a continuous function of height would perform. On \texttt{test}, \certReps{} fresh rollouts per cell gave differences of \bhTableMinusRolloutForty{} at $T=40$, \bhTableMinusRolloutFortyFour{} at $T=44$ and \bhTableMinusRolloutFortyEight{} at $T=48$ (exploratory).

\begin{figure}[t]
\centering
\includegraphics[width=0.86\columnwidth]{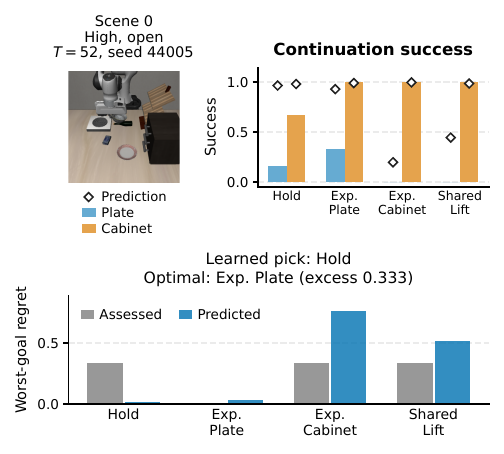}
\caption{Failure diagnosis on \texttt{test} (\texttt{Scene 0}, \texttt{high\_open}, $T=52$). In the upper plot, bars show assessed success and diamonds give predictions. The head predicts high success for Hold ($\hat{S}_{\mathrm{plate}}=0.96$), whereas Hold succeeds 1 of 6 times on \texttt{plate}, incurring \fcExcessReg{} excess regret.}
\label{fig:failure}
\end{figure}

\paragraph{Paraphrases and longer delay:} Giving the head unseen paraphrases of both instructions on \texttt{test} yields \testParaReg{} regret and \testParaMac{} macro success (Table~\ref{tab:ablations}), with the prefixes and the rollouts under the original wording. Resampling the $d=8$ checkpoints to $d=12$ on 16 scenes reaches \dTwelveFullReg{} regret against \dTwelveOracleReg{} for Oracle Minimax (\dTwelveOracleCI{}). Pre-action heads misrank the primary prefix in \fcPrimaryCount{} of $120$ scene evaluations (Figure~\ref{fig:failure}).

\paragraph{Per-scene certificates:} With the 12 stored replicates per cell, the test of Proposition~\ref{prop:cert} leaves every \texttt{test} scene \texttt{inconclusive} (Figure~\ref{fig:certs_ablations}a). Therefore, we locked the head's picks and collected \certReps{} fresh replicates per cell on the same scenes and prefixes (\certBranches{} branches). At $T=52$, the test of Proposition~\ref{prop:locked} certifies $R(\hat{u})\le 0.15$ on \certNFiftyTwo{} of 40 scenes (all \certMovePicks{} moving picks and \certHoldN{} of \certHoldPicks{} Hold picks), whereas the simultaneous test of Proposition~\ref{prop:cert} certifies a moving prefix in no scene from the same replicates. In the remaining scenes another prefix succeeds where Hold fails in \certFailLossMin{} to \certFailLossMax{} of \certReps{} replicates. None of these differences sufficed to establish that regret exceeded the tolerance. At $T=36$, where the head is less accurate, \certNThirtySix{} scenes are certified and \certRefutedThirtySix{} are shown to exceed the tolerance. The counts at $T=40$, $44$ and $48$ are \certNForty{}, \certNFortyFour{} and \certNFortyEight{}. Most of the gain comes from testing one prefix fixed in advance: with a bound that ignores the shared noise, the test still certifies \certUnpairedFiftyTwo{} scenes at $T=52$. The error bound of 0.05 holds for each scene separately and not simultaneously over the 40 scenes.

\paragraph{Additional simulation cohorts:} Table~\ref{tab:extensions} summarizes \extensionBranches{} additional branches from three cohorts. The first tests whether the original two-goal head can handle the addition of the stove as a third destination without retraining. Pre-grasp object choice starts with an empty gripper and uses a single head trained on both task families. The OpenVLA-7B experiment refits a head on the frozen autoregressive policy's own training rollouts. The selector has lower observed regret than Always Shared in all three cohorts (the pre-grasp interval touches zero). The reduction relative to Hold is significant only for OpenVLA-7B, whereas the three-goal and pre-grasp intervals include zero.

\begin{table}[!t]
\centering
\caption{Extension tests ($N$ scenes). $R$ and macro success use the learned ensemble. Hold and Shared $\Delta R$ are regret reductions against Hold and Always Shared (layout-cluster bootstrap, 95\%).}
\label{tab:extensions}
\scriptsize
\setlength{\tabcolsep}{2.5pt}
\resizebox{\columnwidth}{!}{\input{tables/tab_extensions_inner.tex}}
\end{table}

\begin{table}[t]
\centering
\caption{Worst-goal regret at $T=52$, six-prefix library. Consensus: the locked \texttt{test} scenes and seeds (40). Factorial: 72 scenes on 12 layouts (three bowl heights, two bottle placements), with subsets Mid height and Crossed (\texttt{low\_open}, \texttt{high\_obstructed}). Heads: three-seed ensembles trained on the four original prefixes, the Retrained Head also on factorial \texttt{train}. All lookups and heads are fitted on training cohorts.}
\label{tab:part2}
\scriptsize
\setlength{\tabcolsep}{2.5pt}
\resizebox{\columnwidth}{!}{\input{tables/tab_part2_inner.tex}}
\end{table}

\paragraph{Chunk consensus:} Two added prefixes are derived from the explicit-goal chunks. Chunk Consensus adapts the shared-prefix rule of Premover~\cite{park2026premover}: it executes the mean of the goal chunks while every action component agrees within \conTol{} and then holds. Premover instead compares cumulative translation and gripper commands, executes at most three steps of the top-ranked chunk and adds a readiness gate. To isolate the effect of agreement between motions, we applied its consensus test to our two goal chunks without the readiness gate. On the saved chunks, this rule moves the arm by one step in \repPremoverMovesLow{} of the \repLowScenes{} \texttt{low\_obstructed} scenes (\repOursMovesLow{} for our adaptation) and never in \texttt{high\_open}, so both stay close to Hold. Executed live on the \texttt{test} scenes with the same noise, after the head was locked, this adaptation has regret \livePremoverReg{} at $T=52$, slightly below Hold (\livePremoverMinusHold{}) but \livePremoverMinusHead{} above the head. Componentwise Consensus keeps each action component whose sign and value agree across goals and holds the others. On the locked \texttt{test} scenes and seeds (Table~\ref{tab:part2}), Chunk Consensus executes no step in all \conZeroStepsHigh{} \texttt{high\_open} scenes and at most three steps in \texttt{low\_obstructed}, so it behaves like Hold (regret \conChunkReg{} against \conHoldReg{}) and trails the locked head (\conEnsSixReg{}) by \conChunkMinusEns{}. Componentwise Consensus keeps the shared upward component. As a result, it behaves like Always Shared: it preserves both goals in \texttt{low\_obstructed} but loses \texttt{plate} in \texttt{high\_open} (regret \conDimReg{}, \conDimMinusEns{} relative to the head). Thus, agreement among the policy's own chunks does not indicate which motion keeps both goals attainable. With all six prefixes, the head is not significantly different from the head restricted to the original four (\conSixMinusFour{}).

\paragraph{Factorial layouts:} Two exploratory cohorts cross three bowl heights (\texttt{low}, \texttt{mid} and \texttt{high}) with the two bottle placements. The 96 scenes in factorial \texttt{train} serve only to fit lookups and retrain the head. Factorial \texttt{test} uses \facScenes{} scenes on \facGroups{} layouts with initial states from another LIBERO-Goal task. The manipulation task stays the same and all six prefixes are scored on \texttt{assessment} replicates.

At $T=52$, the regret cost of choosing a prefix from a scene that differs only in bottle placement is \facObstructionEffect{} (95\% cluster interval). This cost is at most \facObstructionEffectMax{} at any deadline and at most \facObstructionSameMax{} on the \texttt{low} and \texttt{high} scenes alone. Changing height by one level costs \facHeightAdjEffect{} at the same deadline and at least \facHeightAdjMin{} across deadlines.

Training excluded the \texttt{mid} height as well as the crossed layouts and the initial states used here. On these scenes the locked head reaches \facLockedReg{} regret against \facHoldReg{} for Hold and \facOracleReg{} for Oracle Minimax (Table~\ref{tab:part2}). A three-class height lookup fitted on factorial \texttt{train} (cuts at \facCutLow{} and \facCutHigh{}\,m) and a lookup given the true regime label both reach \facLookThreeReg{} and are better than the head at $T=52$ (\facLookThreeMinusLocked{}). At intermediate deadlines the order reverses: the head is better than the height lookup at $T=40$ (\facLookThreeMinusLockedForty{}) and than the regime-label lookup at $T=40$ and $T=44$ (\facRegimeMinusLockedForty{} and \facRegimeMinusLockedFortyFour{}), so there its choices are not those of a regime table fitted on the training layouts.

Retraining on factorial \texttt{train} did not improve the results. With the four original prefixes the retrained head reaches \facRetrainedFourReg{} regret against \facLockedFourReg{} for the locked head. With six prefixes the retrained head selects Componentwise Consensus in \facDimPicksHighRetrained{} of the \facHighScenes{} \texttt{high} scenes compared with \facDimPicksHighLocked{} for the locked head. Neither head was trained on this prefix. Its regret is \facDimRegHigh{} in these scenes and the retrained head reaches \facRetrainedReg{} overall.

\paragraph{Grasping a wine bottle:} OpenVLA-OFT grasps \texttt{wine\_bottle\_1} with the wrist turned by about $90^\circ$ for the rack and pointing down for the cabinet top, so a prefix that starts one grasp can remove the other goal. When the gripper started immediately above the bottle with the wrist already turned, the wrist alone fixed the reachable goal and every prefix gave the same outcome. The exploratory cohorts start on the policy's approach at 0.27 or 0.19\,m above the bottle. Each start uses either the original wrist orientation or one rotated halfway toward the orientation needed to grasp the bottle for the rack. A head with the locked architecture and hyperparameters is trained on \wineTrainScenes{} scenes with the epoch chosen on \wineValScenes{}. The \texttt{test} split contains \wineScenes{} scenes on \wineGroups{} layouts from the initial states of another task. We score the head at \wineNT{} deadlines between \wineTmin{} and \wineTmax{} ticks. The best fixed prefix changes with the deadline (Explicit Cabinet at $T=\wineTmin{}$ with regret \wineCabRegFirst{}, Chunk Consensus from $T=\wineChunkBestFrom{}$), and Explicit Rack, which commits the rack grasp, has regret of at least \wineRackRegMin{}. The head reaches regret between \wineHeadRegMin{} and \wineHeadRegMax{}, against between \wineOracleRegMin{} and \wineOracleRegMax{} for Oracle Minimax, and the locked bowl head is worse than it at \wineBowlWorse{} of them. However, a height lookup fitted on wine \texttt{train} is not significantly different from the head at all \wineNT{} deadlines, a five-nearest-neighbor lookup on proprioception is better at $T=140$ (\wineKnnMinusHeadFourteen{}), and Chunk Consensus is worse only at $T=\wineTmin{}$ (\wineChunkMinusHeadFirst{}). A lookup given the true wrist label is worse than the head at \wineWristWorse{} deadlines, so, as in the bowl scenes, the start height contains most of the information needed for selection.

\paragraph{Policy specificity across architectures:} We replayed the \polBranches{} branches from the \polScenes{} OpenVLA-7B test scenes under OpenVLA-OFT. The two policies received identical initial observations down to the last byte and executed the same prefixes under the same noise sequences. The median difference between restored states was \restoreMedianDiff{} with a maximum of \restoreMaxDiff{}. A repeat collection using the same policy changed the outcome in 25/3,840 branches. At $T=52$, the matrices differ by \polAbsDiff{} per cell and the policies select different prefixes on \swapBowlDisagree{} of scenes. Selecting with the other policy's \texttt{selection} rollouts raises regret from \polOwnSevenB{} to \polOtherSevenB{} on OpenVLA-7B (\polDiffSevenB{}, 54.4\% Hold competence vs.\ 85.6\% for OFT) and from \polOwnOFT{} to \polOtherOFT{} on OpenVLA-OFT (\polDiffOFT{}), excluding zero in \polPositiveCount{} of 10 pairs. For each scene let $c_g=|U|^{-1}\sum_{u\in U}E(u,g)$. Averaging over scenes gives $\thASevenBShift{}$ for $\max_g |c_g|$ and $\thASevenBDadv{}$ for $d_{\mathrm{adv}}$. The mean clipped bound in Corollary~\ref{cor:policy_span} is \thASevenBTwoD{}.

\paragraph{Native starts with two OpenVLA-OFT checkpoints:} A locked confirmatory cohort removes the two start-height classes of the held-bowl scenes, which are \eOneClassGap{}\,cm apart. Initial gripper positions differ by at most \eOnePoseSpread{}\,cm per axis across \eOneScenes{} native LIBERO-Goal scenes comprising \eOneGroups{} layout pairs and \eOneBranches{} branches. The robot must place either the bowl or the wine bottle on top of the cabinet. It can hold with the gripper open, approach either object using the four-suite checkpoint or execute the midpoint of the two motions. Replaying the frozen prefixes and noise under a goal-only OpenVLA-OFT checkpoint of similar competence (\eOneBestBowlB{} and \eOneBestWineB{} versus \eOneBestBowlA{} and \eOneBestWineA{}) makes minimax picks disagree on \eOneDisagree{} of scenes. Selecting with the other policy's \texttt{selection} rollouts raises regret by \eOneTransferAB{} for the goal-only policy and by \eOneTransferBA{} for the four-suite policy. The mean span is \thAOneDadv{} and the mean of $\max_g|c_g|$ is \thAOneShift{}. After clipping both bounds at one, the span bound is strictly smaller than the sup norm bound on \thAOneTightPct{} of scenes at $T=98$ and \thAOneNinetyTightPct{} at $T=90$. At $T=98$, the ensemble trained on both task families reaches \eOneHeadReg{} regret against \eOneOracleReg{} for Oracle Minimax and \eOneSharedReg{} for the prespecified midpoint baseline (\eOneSharedMinusHead{}), yet is not significantly different from Hold (\eOneHoldReg{}, \eOneHoldMinusHead{}). Post hoc lookups that leave out the scored layout pair are not significantly better than Hold either: nearest neighbors on start height reach between \eOneKnnMin{} and \eOneKnnMax{} for 3 to 11 neighbors (permutation $p=\eOneKnnPerm{}$ after this scan), and the best prefix of the same source task reaches \eOneTaskReg{}. 

We also developed a second head on these scenes, retrained with each layout pair left out. Choosing features, learner and hyperparameters inside the folds reaches \vTwoReg{} (\vTwoMinusHold{} against Hold), and \texttt{FastSpatialHead} retrained in the same folds reaches \vTwoSpatialReg{} (\vTwoSpatialMinusHold{}). Both stay below the gain of $0.09$ that we had required before collecting a fresh confirmatory cohort, so none was collected. 

\paragraph{Decoding on native starts:} When the \batchTwoTicks{} ticks of batched decoding are charged to the three VLA-generated prefixes, the advantage of rollout selection over Hold falls from \eOneRoomZero{} to \eOneRoomLag{} at $T=98$, and from \eOneRoomZeroNinety{} to \eOneRoomLagNinety{} at $T=90$. This exploratory comparison cannot isolate the effect of decoding time because the delayed motions used the corrected restore whereas Hold and the undelayed motions used the original restore. Evaluating exploratory \texttt{FastSpatialHead} (trained on \fastEOneTrainN{} scenes) at zero lag over the same four prefixes gives \fastEOneRegLZero{} at $T=98$, trailing Hold (\fastEOneHoldLZero{}), the unified MLP (\fastEOneUniLZero{}, contrast \fastEOneGainVsUniLZero{}) and Oracle Minimax (\eOneOracleReg{}).

A separate comparison uses Hold and four fixed lifts that move along $\pm x$ or $\pm y$ without a VLA call using normalized commands of $0.25$ upward and $0.45$ sideways. With a lag of $L=1$ the oracle selects Hold in 40/40 scenes and attains \fastEOneRegKinLOne{} regret. Thus, these lifts do not provide the better positioning before the grasp that the policy prefixes provide (oracle regret \eOneOracleReg{}).

\paragraph{SmolVLA:} We repeated the swap with flow-matching SmolVLA~\cite{shukor2025smolvla} on an exploratory subset of 10 clusters (\smolSwapN{} paired scenes from tasks 3, 5, 6 and 7). At $T=98$, SmolVLA achieves \smolFixedMacroNinetyEight{} macro success with the best prefix per scene against \smolHoldMacroNinetyEight{} for Hold. Allowing a separate prefix for each goal increases the best attainable macro success to \smolBestMacroNinetyEight{}.

At $T=98$, the two policies choose different prefixes on \smolSwapDisagree{} of the scenes in this subset. Transferring choices from OFT to SmolVLA increases regret by \smolExcessOftToSmol{} and the reverse transfer costs \smolExcessSmolToOft{} (mean $d_{\mathrm{adv}}=\smolSwapDAdv{}$). At $T=90$, the policies disagree on \smolDisagreeNinety{} of scenes, and the transfer from SmolVLA to OFT costs \smolExcessSmolToOftNinety{}, whereas the interval in the other direction includes zero (\smolExcessOftToSmolNinety{}). Both OpenVLA-OFT checkpoints succeed on both goals in \eOneBothA{} and \eOneBothB{} of matched pairs.

Before any outcome of the native-start cohort was computed, the transfer endpoint was amended to the contrast between the two policies' rollout selections above. After the analysis, a correction of the tie-break rule (from alphabetical order to the earliest candidate index) moved the two transfer estimates from $+0.195$ and $+0.125$ to their reported values without changing any conclusion. Both changes are recorded in the lock record of this cohort.

\begin{table*}[t]
\centering
\caption{Policy swaps with the same starts, prefixes and noise (95\% intervals). Differ gives the fraction of starts with different choices. Cost $A{\to}B$ is the additional regret of policy $B$ when it uses the prefix selected by $A$. Mean gain is the increase in success in percentage points when each policy selects its own prefix, averaged over both policies. Only the mean gain at $T=98$ was prespecified for the replication.}
\label{tab:swaps}
\footnotesize
\renewcommand{\arraystretch}{1.06}
\setlength{\tabcolsep}{5pt}
\input{tables/tab_swaps_inner.tex}
\end{table*}

\paragraph{Replication of the policy swap:} We chose mean success gain (Table~\ref{tab:swaps} and Figure~\ref{fig:findings}a) after seeing the first swaps and prespecified it at $T=98$ as the sole primary contrast on \repStarts{} new native starts (\repBranches{} branches per checkpoint). For each prefix and goal, we used four rollouts for selection and four independent rollouts for assessment. Using each checkpoint's own choices improved success by \repPoints{} percentage points on average, compared with \swapNativePoints{} in the first study. The checkpoints disagreed on \repDisagree{} of starts, down from \eOneDisagree{}. The individual gains were \repPointsA{} points for the four-suite checkpoint and \repPointsB{} for the goal-only checkpoint, and only the latter interval excludes zero.

We also selected a single prefix for each checkpoint by minimizing mean regret on the selection rollouts of all other starts. At $T=98$, the fixed rule increased regret on the excluded starts by \repFixedA{} for the four-suite checkpoint and \repFixedB{} for the goal-only checkpoint relative to choosing separately for each start. At $T=90$, both intervals included zero (\repFixedANinety{} and \repFixedBNinety{}).

\paragraph{Task-suite competence and visual shortcuts:} In a LIBERO-Object pilot (\objPilotBranches{} branches), neither OpenVLA-OFT checkpoint completed both goals in any of \objPilotPairs{} matched pairs, as expected when the prompt is ignored, giving a plug-in Proposition~\ref{prop:lambda} floor of \objBoundLB{} on the \objBoundScenes{} scenes where each goal succeeds under some prefix (\objBoundRho{} observed). Single deterministic rollouts per task on LIBERO-Spatial likewise trigger shortcutting on \gateSpatialWrongOne{} of \gateSpatialTasks{} alternate prompts~\cite{fang2026when,li2026wormhole}, whereas an exploratory 12-scene LIBERO-10 \texttt{LIVING\_ROOM\_SCENE2} cohort (288 branches, near ceiling with \lTenHoldReg{} Hold regret at $T=215$ and 0.056 at $T\in\{195,205\}$) places the wrong object in \lTenWrongRate{} of them.

\section{Limitations}
\label{sec:limitations}

The main experiments use a single family of simulated LIBERO-Goal scenes in which the starting height identifies the layout. The head improved on a height lookup at only one of five deadlines. On native starts neither the jointly trained ensemble nor a height lookup significantly improved on Hold at $T=98$. The swaps across architectures (\polScenes{} scenes each), factorial layouts, consensus rules and delay tests on reused scenes were exploratory. We did not repeat every study after correcting the simulator restore.

Our estimates assume a fixed initial state and a specified distribution of actuator noise together with a finite set of motions and a known time of clarification. An unanticipated instruction may require more time than the robot has left after the selected motion. Decoding in advance also requires a stable scene and roughly 0.3\,s of advance notice. Spoken clarification and physical execution remain untested.

\section{Conclusion}
\label{sec:conclusion}

Lifting the bowl helped OpenVLA-OFT clear a bottle on the way to the cabinet but left too little time to reach the plate when the bowl started high. The cost of a motion also depended on the policy that took over after clarification. Exchanging choices between two OpenVLA-OFT checkpoints cost \repPoints{} percentage points of success on average over \repStarts{} new starts. The head improved on a height lookup at $T=40$ when both chunks were available in advance. Once decoding took \batchTwoTicks{} of the 8 ticks, we found no significant gain over using gripper height to choose whether to hold or lift.

\appendices

\section{Runtime Allowlist, Architecture Dimensions, and Pre-Test Lock}
\label{app:arch}

The input check runs before feature caching and inference to exclude simulator state and future observations. Both the initial \texttt{agentview} image ($256\times 256\times 3$ \texttt{uint8}) and wrist image ($256\times 256\times 3$ \texttt{uint8}) use RGB. In addition to these images, the predictor receives 8-D proprioception and the candidate instructions $G$ together with the fixed $[d,7]$ action prefixes $U(h_0)$ and timing information $(d,T_q)$.

The code raises an exception if an input contains simulator variables (\texttt{qpos} or \texttt{qvel}) or bounding boxes for objects or obstacles. The extractor reads the initial observation and prefix references from the selection records. It checks for a single observation with tick and elapsed time equal to zero and rejects outcome fields. The collector determines when an image was acquired. Neither the realized goal before tick $d$ nor \texttt{assessment} records enter the predictor.

Table~\ref{tab:app_arch} details the modality projections of the locked \texttt{RecoverabilityMLP} ($h=256$, $h/2=128$, $h/4=64$). Each $4{,}096$-D feature vector from frozen OpenVLA-OFT is normalized to unit L2 norm. For proprioception and prefix summaries as well as kinematic alignment and timing, we standardize each input using only \texttt{train} statistics. Dividing each standardized vector by $\sqrt{\text{dim}}$ gives each stream an $\mathcal{O}(1)$ scale. Fused features ($576$-D) pass through $\text{LayerNorm}(576)\to\text{GELU}\to\text{Dropout}(0.1)\to\text{Linear}(576,256)\to\text{GELU}\to\text{Linear}(256,1)$.

\begin{table}[ht]
\centering
\caption{Branch dimensions and masking rules of locked \texttt{RecoverabilityMLP} ($h=256, d=8$).}
\label{tab:app_arch}
\scriptsize
\renewcommand{\arraystretch}{0.92}
\setlength{\tabcolsep}{2.8pt}
\resizebox{\columnwidth}{!}{%
\begin{tabular}{llcl}
\toprule
Branch & Input Representation & Dim $\to$ Proj & Zeroed In \\
\midrule
Visual & Primary + wrist VLM tokens & $8192 \to 128$ & n/a \\
Proprio. & Raw + z-scored 8-D state & $16 \to 64$ & n/a \\
Goal & Prompt + LLM query + $\hat{a}^{(g)}$ & $8248 \to 128$ & \texttt{no\_goal} \\
Prefix & \texttt{Conv1d}(7$\to$32,$k{=}3$) + 8 stats & $264 \to 128$ & \texttt{no\_prefix} \\
Align. & MSE/cosine $(u,\hat{a}^{(g)})$ & $7 \to 64$ & \texttt{no\_prefix}, \texttt{no\_goal} \\
Time & $[d/65, T_q/65, \Delta/65, (\Delta/65)^2]$ & $4 \to 64$ & \texttt{no\_time} \\
\bottomrule
\end{tabular}}
\end{table}

The validation sweep compared $h\in\{128,256\}$ and $\eta\in\{10^{-4},3\times 10^{-4}\}$ over 3 seeds (44004 to 44006). Training used AdamW with weight decay $10^{-2}$ and cosine decay over 150 epochs on \texttt{train} \texttt{selection} counts. The setting $(h=256,\eta=3\times 10^{-4})$ achieved the lowest 3-seed mean NLL on \texttt{val} \texttt{selection} at $T=52$. The selected model reached an NLL of $0.1890$ with Brier score $0.0413$ and best epochs 42/18/21. The additive linear control reached $0.4553$ NLL on the same validation data. Before collecting \texttt{test} we fixed the selected model and recorded its SHA-256 hash.

The exploratory \texttt{FastSpatialHead} uses width $h=128$ and pools the projected patches by averaging over a $4\times 4$ grid per camera to obtain 32 tokens. Each token is projected to $h$ and normalized before adding an embedding for its camera, row and column. The query combines a goal text embedding ($4{,}096\to 128$) with projections of the prefix ($\to 128$) and proprioception ($16\to 64$). The prefix representation includes raw actions, eight summary statistics and features from \texttt{Conv1d}(7$\to$32, $k{=}3$). After projection to $h$ the query attends to the 32 tokens through four heads with dropout 0.1. The attended vector, the three query parts and the deadline features ($4\to 64$) are fused ($512$-D) and pass through $\text{LayerNorm}\to\text{GELU}\to\text{Dropout}(0.1)\to\text{Linear}(512,128)\to\text{GELU}\to\text{Linear}(128,1)$.

AdamW uses a learning rate of $3\times 10^{-4}$ and weight decay $10^{-2}$ with cosine decay over 150 epochs. Training clips the gradient norm at 2 and weights the loss on prefix differences by $\lambda=0.5$ for seeds 52001 to 52003. When restricted to Hold and Shared Lift, the ensemble computes worst-goal regret from its own two predicted rows, since the other two rows would need the VLA chunks as input. Its choices are scored against the attainable reference over all four prefixes, as for every selector.

\section{Certification Self-Difference and Masked Binomial Cross-Entropy}
\label{app:proofs}

\noindent\textbf{Exact zero self-difference in Proposition~\ref{prop:cert}:} A naive interval bound on $D_g(u)=\max_{v\in U}(S_g(v)-S_g(u))$ would include $v=u$ and substitute $H_g(u)-L_g(u)>0$, preventing certification of that candidate at tolerance $\tau < \max_g(H_g(u)-L_g(u))$. Writing $D_g(u)=\max(\{0\}\cup\{S_g(v)-S_g(u):v\neq u\})$ uses the exact identity $S_g(u)-S_g(u)=0$ so that $b_g(u)=0$ is attainable whenever $H_g(v)\le L_g(u)$ for all $v\neq u$. When the prespecified moving subset $M\subseteq U$ is empty, certification returns \texttt{no\_move}, so an empty action set is not reported as \texttt{inadequate}.

\paragraph{Boundary stability of masked BCE:} In~\eqref{eq:bce}, cells with $n_c=0$ are masked out of $\mathcal{V}$, whereas observed zero-success ($k_c=0, n_c>0$) and full-success ($k_c=n_c>0$) cells remain active with target rates $p_c=k_c/n_c\in\{0,1\}$. Computing the loss via the numerically stable softplus identity $\log(1+e^{z_c}) - p_c z_c$ yields bounded gradient $\sigma(z_c)-p_c\in[-1,1]$ across all boundary rates without log-zero singularities.

\section{Physical Replay Considerations}
\label{app:hw}

Table~\ref{tab:app_hw} summarizes the programmatic checks enforced by \texttt{OfflineHardware}\allowbreak\texttt{ReplayAdapter} and \texttt{HardwareSafetyContract} prior to physical commissioning. Live motion is rejected unless both external authorization and operator readiness flags are asserted, and snapshot methods \texttt{save()}/\texttt{restore()} raise \texttt{NotImplemented}\allowbreak\texttt{Error} because physical rollouts cannot branch identically. The planned 60-trial schedule crosses 2 matched layouts and 2 goals (\texttt{plate} and \texttt{cabinet}) with 3 selectors (Hold, Always Shared and Learned Minimax). The design counterbalances these conditions across 5 randomized reset blocks with two predeclared exclusions (\texttt{operator\_estop\_unrelated} and \texttt{camera\_disconnect}). Any drop or collision related to the task counts as a failure.

\begin{table}[ht]
\centering
\caption{Programmatic hardware safety contract checks enforced before physical deployment.}
\label{tab:app_hw}
\scriptsize
\renewcommand{\arraystretch}{0.92}
\setlength{\tabcolsep}{3pt}
\resizebox{\columnwidth}{!}{%
\begin{tabular}{ll}
\toprule
Contract Field & Enforced Value / Invariant \\
\midrule
Coordinate frame & \texttt{osc\_pose\_delta} (7-D, 20\,Hz) \\
Per-step motion bounds & $\|\Delta p\|_\infty \le 1.0$, $\|\Delta r\|_\infty \le 1.0$ (normalized) \\
Gripper / hold semantics & Gripper $\in[-1,1]$, hold $= [0,\dots,0,+1]$ \\
Camera modalities & Primary + wrist \texttt{rgb\_uint8\_hwc} required \\
Clock synchronization & $|t_{\mathrm{cam}} - t_{\mathrm{ctrl}}| \le 50$\,ms \\
Reveal boundary & Mandatory action-queue and cache flush at tick $d$ \\
\bottomrule
\end{tabular}}
\end{table}

\section*{Acknowledgment}
We used generative AI tools to help check mathematical arguments, design experiments, implement the methods and analyze the results. We also used these tools to prepare figures and tables, and revise the manuscript. The authors take responsibility for the content of the paper.

\bibliographystyle{IEEEtran}
\bibliography{references}

\end{document}

%% file: tables/paper_numbers.tex
\newcommand{\totalRealBranches}{17{,}792}
\newcommand{\pilotOracleReg}{0.0104}
\newcommand{\pilotSharedReg}{0.1458}
\newcommand{\pilotGeomReg}{0.1510}
\newcommand{\pilotHoldReg}{0.2188}
\newcommand{\pilotGainEst}{$+$0.141}
\newcommand{\pilotGainCI}{[$-$0.005, $+$0.365]}

\newcommand{\decGeomReg}{0.4097}
\newcommand{\decGainEst}{$+$0.194}
\newcommand{\decGainCI}{[$+$0.115, $+$0.285]}
\newcommand{\decLossEst}{$-$0.099}
\newcommand{\decLossCI}{[$-$0.148, $-$0.055]}
\newcommand{\decTimeEst}{$+$1.77}
\newcommand{\decTimeCI}{[$+$1.01, $+$2.53]}

\newcommand{\valCompMacro}{91.7\%}
\newcommand{\valFullReg}{0.0000}
\newcommand{\valFullMac}{95.3\%}
\newcommand{\valFullNLL}{0.159}
\newcommand{\valFullBrier}{0.029}
\newcommand{\valFullRank}{97.2\%}
\newcommand{\testCompMacro}{98.1\%}
\newcommand{\testFullReg}{0.0375}
\newcommand{\testFullMac}{95.2\%}
\newcommand{\testFullTime}{40.87}

\newcommand{\testSeedReg}{0.0278}
\newcommand{\testSeedRegSD}{0.0039}

\newcommand{\testFullNLL}{0.220}
\newcommand{\testFullBrier}{0.042}
\newcommand{\testFullECE}{0.039}
\newcommand{\testFullRank}{94.4\%}

\newcommand{\testHeadMs}{0.79}
\newcommand{\testOracleReg}{0.0333}

\newcommand{\testHoldReg}{0.2667}

\newcommand{\testGeomRegThree}{0.325}
\newcommand{\testMaximinDiffPicks}{3}

\newcommand{\testSingleReg}{0.1083}

\newcommand{\testMaximinReg}{0.0333}
\newcommand{\testHoldRegLow}{0.467}

\newcommand{\testSharedRegHigh}{0.558}

\newcommand{\decHoldRegLow}{0.354}
\newcommand{\decSharedRegHigh}{0.451}
\newcommand{\dlHoldTight}{between 0.45 and 0.82}
\newcommand{\dlSharedTight}{between 0.52 and 0.61}

\newcommand{\skewMinimax}{0.037}
\newcommand{\skewPostRange}{between 0.025 and 0.037}
\newcommand{\skewCommitRange}{between 0.33 and 0.44}
\newcommand{\testGainSharedBonf}{$+$0.242 [$+$0.121, $+$0.367]}
\newcommand{\testGainHoldBonf}{$+$0.229 [$+$0.121, $+$0.338]}
\newcommand{\testGainGeomBonf}{$+$0.287 [$+$0.125, $+$0.450]}
\newcommand{\testTimeHoldBonf}{$+$2.22 [$+$1.67, $+$2.80]}
\newcommand{\testGainOracleBonf}{$-$0.004 [$-$0.029, $+$0.025]}
\newcommand{\testLinReg}{0.2042}
\newcommand{\testLinNLL}{0.438}

\newcommand{\testNoPrefReg}{0.2667}
\newcommand{\testNoPrefRank}{50.0\%}
\newcommand{\testNoGoalReg}{0.0333}

\newcommand{\testNoGoalRank}{78.2\%}
\newcommand{\testNoTimeECE}{0.162}
\newcommand{\testNoTimeReg}{0.0792}
\newcommand{\testParaReg}{0.0292}
\newcommand{\testParaMac}{95.8\%}

\newcommand{\dTwelveCompMacro}{100.0\%}
\newcommand{\dTwelveFullReg}{0.0156}

\newcommand{\dTwelveOracleCI}{$+$0.031 [$+$0.000, $+$0.078]}

\newcommand{\dTwelveOracleReg}{0.0469}

\newcommand{\testRedBref}{0.0375}
\newcommand{\testRedMac}{95.2\%}
\newcommand{\testOmitCabRecall}{1.00}
\newcommand{\testOmitPltRecall}{0.90}

\newcommand{\testOmitCabReg}{0.1167}
\newcommand{\testOmitPltReg}{0.4000}
\newcommand{\fcExcessReg}{0.333}
\newcommand{\fcPrimaryCount}{10}

\newcommand{\seqTwoMs}{384.0}

\newcommand{\batchTwoMs}{310.3}
\newcommand{\batchTwoTicks}{7}
\newcommand{\oneChunkMs}{182.9}
\newcommand{\oneChunkTicks}{4}
\newcommand{\batchMaxDiff}{0.055}

\newcommand{\oracleSeconds}{56.3}
\newcommand{\lookupThreshold}{1.026}

\newcommand{\lookupDiffForty}{$+$0.113 [$+$0.033, $+$0.204]}

\newcommand{\lookupRegFiftyTwo}{0.033}

\newcommand{\lookupDiffFiftyTwo}{$-$0.004 [$-$0.012, $+$0.000]}
\newcommand{\extensionBranches}{7{,}952}
\newcommand{\polBranches}{1{,}280}
\newcommand{\polScenes}{20}
\newcommand{\polAbsDiff}{0.376}

\newcommand{\polOwnSevenB}{0.163}
\newcommand{\polOtherSevenB}{0.375}
\newcommand{\polOwnOFT}{0.150}
\newcommand{\polOtherOFT}{0.312}
\newcommand{\polDiffSevenB}{$+$0.212 [$+$0.050, $+$0.350]}
\newcommand{\polDiffOFT}{$+$0.163 [$+$0.025, $+$0.300]}
\newcommand{\polPositiveCount}{6}

\newcommand{\restoreMaxDiff}{$3.3\times 10^{-4}$}
\newcommand{\restoreMedianDiff}{$3.1\times 10^{-11}$}

\newcommand{\conTol}{0.2}
\newcommand{\conChunkReg}{0.242}
\newcommand{\conDimReg}{0.150}
\newcommand{\conEnsSixReg}{0.054}
\newcommand{\conHoldReg}{0.271}

\newcommand{\conChunkMinusEns}{$+$0.188 [$+$0.096, $+$0.283]}
\newcommand{\conDimMinusEns}{$+$0.096 [$+$0.042, $+$0.154]}

\newcommand{\conSixMinusFour}{$+$0.017 [$-$0.012, $+$0.062]}
\newcommand{\conZeroStepsHigh}{20}

\newcommand{\facScenes}{72}
\newcommand{\facGroups}{12}
\newcommand{\facLockedReg}{0.037}

\newcommand{\facLookThreeReg}{0.005}

\newcommand{\facOracleReg}{0.014}
\newcommand{\facHoldReg}{0.190}

\newcommand{\facLookThreeMinusLocked}{$-$0.032 [$-$0.069, $-$0.005]}

\newcommand{\facObstructionEffect}{$+$0.021 [$+$0.000, $+$0.051]}
\newcommand{\facHeightAdjEffect}{$+$0.273 [$+$0.178, $+$0.366]}
\newcommand{\facHeightAdjMin}{0.237}
\newcommand{\facObstructionSameMax}{0.045}

\newcommand{\facLockedFourReg}{0.023}
\newcommand{\facLookThreeMinusLockedForty}{$+$0.118 [$+$0.037, $+$0.204]}
\newcommand{\facRegimeMinusLockedForty}{$+$0.134 [$+$0.058, $+$0.218]}

\newcommand{\facRegimeMinusLockedFortyFour}{$+$0.069 [$+$0.002, $+$0.155]}
\newcommand{\facCutLow}{0.99}
\newcommand{\facCutHigh}{1.07}

\newcommand{\facObstructionEffectMax}{0.049}

\newcommand{\facRetrainedReg}{0.088}
\newcommand{\facRetrainedFourReg}{0.032}
\newcommand{\facDimPicksHighLocked}{10}
\newcommand{\facDimPicksHighRetrained}{15}
\newcommand{\facHighScenes}{24}
\newcommand{\facDimRegHigh}{0.187}

\newcommand{\repOursMovesLow}{12}
\newcommand{\repPremoverMovesLow}{8}
\newcommand{\repLowScenes}{20}

\newcommand{\wineTrainScenes}{48}
\newcommand{\wineValScenes}{16}
\newcommand{\wineScenes}{32}
\newcommand{\wineGroups}{8}
\newcommand{\wineTmin}{100}
\newcommand{\wineTmax}{170}
\newcommand{\wineNT}{five}
\newcommand{\wineHeadRegMin}{0.086}
\newcommand{\wineHeadRegMax}{0.188}
\newcommand{\wineOracleRegMin}{0.070}
\newcommand{\wineOracleRegMax}{0.156}
\newcommand{\wineRackRegMin}{0.398}
\newcommand{\wineCabRegFirst}{0.078}

\newcommand{\wineChunkBestFrom}{120}
\newcommand{\wineBowlWorse}{three}

\newcommand{\wineWristWorse}{two}
\newcommand{\wineKnnMinusHeadFourteen}{$-$0.031 [$-$0.055, $-$0.008]}
\newcommand{\wineChunkMinusHeadFirst}{$+$0.094 [$+$0.031, $+$0.156]}

\newcommand{\eOnePoseSpread}{4.1}
\newcommand{\eOneClassGap}{12.2}
\newcommand{\eOneKnnMin}{0.230}
\newcommand{\eOneKnnMax}{0.325}
\newcommand{\eOneKnnPerm}{0.09}
\newcommand{\eOneTaskReg}{0.230}
\newcommand{\eOneScenes}{40}
\newcommand{\eOneGroups}{20}
\newcommand{\eOneBranches}{6{,}400}
\newcommand{\eOneHeadReg}{0.240}
\newcommand{\eOneSharedReg}{0.345}
\newcommand{\eOneHoldReg}{0.270}
\newcommand{\eOneOracleReg}{0.150}

\newcommand{\eOneSharedMinusHead}{$+$0.105 [$+$0.010, $+$0.210]}
\newcommand{\eOneHoldMinusHead}{$+$0.030 [$-$0.075, $+$0.125]}
\newcommand{\eOneTransferAB}{$+$0.170 [$+$0.035, $+$0.310]}
\newcommand{\eOneTransferBA}{$+$0.110 [$+$0.025, $+$0.195]}

\newcommand{\eOneDisagree}{57.5\%}
\newcommand{\eOneBestBowlA}{0.955}
\newcommand{\eOneBestWineA}{0.940}
\newcommand{\eOneBestBowlB}{0.975}
\newcommand{\eOneBestWineB}{0.890}
\newcommand{\eOneBothA}{37\%}
\newcommand{\eOneBothB}{27\%}
\newcommand{\objPilotPairs}{400}
\newcommand{\objPilotBranches}{800}
\newcommand{\fixBranches}{3{,}840}
\newcommand{\fixFlips}{35}
\newcommand{\fixHeadReg}{0.0333}
\newcommand{\fixHoldReg}{0.2500}
\newcommand{\delayCostLo}{0.158}
\newcommand{\delayCostHi}{0.454}

\newcommand{\delayHoldMinusHeadFortyEight}{$+$0.050 [$+$0.017, $+$0.087]}

\newcommand{\delayLookMinusNoGoalFortyFour}{$-$0.104 [$-$0.183, $-$0.021]}

\newcommand{\delayChgLutFortyEight}{0.275}

\newcommand{\delayChgNoGoalFortyEight}{0.442}

\newcommand{\delayKinTwoLutFortyEight}{0.096}

\newcommand{\thASevenBDadv}{0.938}

\newcommand{\thASevenBShift}{0.475}
\newcommand{\thASevenBTwoD}{0.963}
\newcommand{\thASevenBPooled}{0.225}
\newcommand{\thAOnePooled}{0.170}
\newcommand{\thAOneTwoD}{0.930}
\newcommand{\thAOneDadv}{0.657}
\newcommand{\thAOneShift}{0.166}
\newcommand{\thAOneTightPct}{18\%}
\newcommand{\thAOneNinetyTightPct}{32\%}
\newcommand{\thBFortyEightExcess}{0.425}
\newcommand{\thBFortyEightSelErr}{0.054}
\newcommand{\thBFortyEightTrunc}{0.371}
\newcommand{\thBFortyEightTruncShare}{87.3\%}

\newcommand{\fastHeldTotalMs}{32.9}
\newcommand{\fastHeldTicks}{1}
\newcommand{\fastEOneTrainN}{40}
\newcommand{\fastEOneRegLZero}{0.310}

\newcommand{\fastEOneUniLZero}{0.240}
\newcommand{\fastEOneHoldLZero}{0.270}

\newcommand{\fastEOneRegKinLOne}{0.270}

\newcommand{\fastEOneGainVsUniLZero}{$-$0.070 [$-$0.150, $+$0.000]}

\newcommand{\fastFourVsLutThirtySix}{$-$0.125 [$-$0.212, $-$0.042]}

\newcommand{\fastVsKinLutFortyFour}{$-$0.104 [$-$0.192, $-$0.037]}

\newcommand{\fastFourVsLutFortyFour}{$-$0.100 [$-$0.188, $-$0.012]}
\newcommand{\fastHeldRegFortyEight}{0.129}
\newcommand{\fastHeldMacroFortyEight}{89.6\%}

\newcommand{\fastVsHoldFortyEight}{$+$0.358 [$+$0.279, $+$0.429]}
\newcommand{\fastVsFullFortyEight}{$+$0.308 [$+$0.217, $+$0.392]}

\newcommand{\delayKinTwoVsChgLutThirtySix}{$+$0.154 [$+$0.100, $+$0.217]}

\newcommand{\smolSwapN}{20}

\newcommand{\smolSwapDisagree}{55.0\%}
\newcommand{\smolDisagreeNinety}{75.0\%}
\newcommand{\smolBestMacroNinetyEight}{86.0\%}
\newcommand{\smolFixedMacroNinetyEight}{75.0\%}
\newcommand{\smolHoldMacroNinetyEight}{60.0\%}

\newcommand{\smolSwapDAdv}{0.980}

\newcommand{\smolExcessOftToSmol}{$+$0.200 [$+$0.080, $+$0.350]}
\newcommand{\smolExcessSmolToOft}{$+$0.150 [$+$0.070, $+$0.240]}
\newcommand{\smolExcessOftToSmolNinety}{$+$0.100 [$-$0.020, $+$0.250]}
\newcommand{\smolExcessSmolToOftNinety}{$+$0.220 [$+$0.120, $+$0.320]}

\newcommand{\gateSpatialWrongOne}{8}
\newcommand{\gateSpatialTasks}{10}

\newcommand{\lTenWrongRate}{0.7\%}
\newcommand{\lTenHoldReg}{0.000}

\newcommand{\objBoundScenes}{4}
\newcommand{\objBoundLB}{0.50}
\newcommand{\objBoundRho}{0.75}
\newcommand{\visionMs}{22}
\newcommand{\livePremoverMinusHead}{$+$0.175 [$+$0.100, $+$0.258]}
\newcommand{\livePremoverMinusHold}{$-$0.054 [$-$0.100, $-$0.013]}
\newcommand{\livePremoverReg}{0.212}

\newcommand{\bhTableMinusRolloutForty}{$+$0.138 [$+$0.048, $+$0.237]}

\newcommand{\bhTableMinusRolloutFortyFour}{$+$0.094 [$+$0.036, $+$0.163]}

\newcommand{\bhTableMinusRolloutFortyEight}{$+$0.038 [$+$0.006, $+$0.078]}

\newcommand{\swapBowlDisagree}{60\%}
\newcommand{\swapNativePoints}{$+$8.2 [$+$4.2, $+$12.5]}

\newcommand{\gxBranches}{4{,}608}
\newcommand{\gxFlips}{37}
\newcommand{\gxGain}{$+$0.184 [$+$0.097, $+$0.278]}
\newcommand{\gxLoss}{$-$0.094 [$-$0.146, $-$0.047]}
\newcommand{\gxTime}{$+$1.90 [$+$1.01, $+$2.89]}
\newcommand{\gxOracleReg}{0.035}
\newcommand{\gxOracleMac}{95.3\%}
\newcommand{\gxSharedReg}{0.219}

\newcommand{\gxHoldReg}{0.194}

\newcommand{\dmGain}{$+$0.026 [$-$0.012, $+$0.061]}
\newcommand{\dmMargin}{0.05}
\newcommand{\dmChargedReg}{0.271}
\newcommand{\dmLiftReg}{0.245}
\newcommand{\dmScenes}{24}
\newcommand{\ctBranches}{6{,}912}
\newcommand{\ctScenes}{48}
\newcommand{\ctLayouts}{24}

\newcommand{\ctChargedThirtySix}{0.455}
\newcommand{\ctFreeThirtySix}{0.731}

\newcommand{\ctLookupMinusHeadForty}{$+$0.174 [$+$0.094, $+$0.257]}

\newcommand{\ctTableMinusRolloutForty}{$+$0.076 [$+$0.010, $+$0.151]}

\newcommand{\ctChargedForty}{0.259}
\newcommand{\ctFreeForty}{0.392}
\newcommand{\ctHeadMacForty}{65.3\%}
\newcommand{\ctLookupMacForty}{49.8\%}

\newcommand{\ctTableMinusRolloutFortyFour}{$+$0.109 [$+$0.042, $+$0.182]}

\newcommand{\repStarts}{60}
\newcommand{\repBranches}{3{,}840}
\newcommand{\repPoints}{$+$2.9 [$+$1.0, $+$5.1]}
\newcommand{\repDisagree}{26.7\%}

\newcommand{\repPointsA}{$+$1.0 [$-$1.7, $+$3.8]}
\newcommand{\repFixedA}{$+$0.242 [$+$0.146, $+$0.338]}

\newcommand{\repPointsB}{$+$4.8 [$+$2.1, $+$7.9]}
\newcommand{\repFixedB}{$+$0.200 [$+$0.125, $+$0.283]}

\newcommand{\repFixedANinety}{$+$0.033 [$-$0.033, $+$0.100]}

\newcommand{\repFixedBNinety}{$-$0.013 [$-$0.071, $+$0.046]}

\newcommand{\certMinN}{19}
\newcommand{\certPropThreeN}{36}
\newcommand{\certNThirtySix}{22}
\newcommand{\certRefutedThirtySix}{13}

\newcommand{\certNForty}{21}

\newcommand{\certNFortyFour}{24}

\newcommand{\certNFortyEight}{34}

\newcommand{\certNFiftyTwo}{37}

\newcommand{\certUnpairedFiftyTwo}{33}

\newcommand{\certReps}{30}
\newcommand{\certBranches}{9{,}600}
\newcommand{\certHoldN}{16}
\newcommand{\certHoldPicks}{19}

\newcommand{\certMovePicks}{21}
\newcommand{\certFailLossMin}{9}
\newcommand{\certFailLossMax}{13}

\newcommand{\steerFlips}{5}
\newcommand{\steerBranches}{192}
\newcommand{\steerArmBranches}{1{,}920}
\newcommand{\steerRerunFlips}{8}
\newcommand{\steerHold}{0.267}

\newcommand{\steerHoldSt}{0.212}
\newcommand{\steerHoldStLow}{0.400}
\newcommand{\steerHoldStHigh}{0.025}
\newcommand{\steerHead}{0.046}
\newcommand{\steerHeadLow}{0.017}
\newcommand{\steerHeadHigh}{0.075}
\newcommand{\steerHeadSt}{0.013}

\newcommand{\steerPrimary}{$+$0.167 [$+$0.083, $+$0.258]}
\newcommand{\steerHoldGain}{$-$0.054 [$-$0.088, $-$0.025]}
\newcommand{\steerHeadGain}{$-$0.033 [$-$0.075, $-$0.004]}
\newcommand{\steerValueThirtySix}{$+$0.508 [$+$0.417, $+$0.588]}
\newcommand{\steerValueStThirtySix}{$+$0.279 [$+$0.179, $+$0.388]}
\newcommand{\eOneRoomZero}{$+$0.120 [$+$0.050, $+$0.195]}
\newcommand{\eOneRoomLag}{$+$0.000 [$-$0.015, $+$0.015]}
\newcommand{\eOneRoomZeroNinety}{$+$0.260 [$+$0.150, $+$0.380]}
\newcommand{\eOneRoomLagNinety}{$+$0.005 [$+$0.000, $+$0.015]}
\newcommand{\vTwoReg}{0.235}
\newcommand{\vTwoMinusHold}{$-$0.035 [$-$0.115, $+$0.050]}
\newcommand{\vTwoSpatialReg}{0.205}
\newcommand{\vTwoSpatialMinusHold}{$-$0.065 [$-$0.155, $+$0.030]}

%% file: figures/pipeline.tex
\begin{tikzpicture}[x=1mm,y=1mm,font=\sffamily\small,inner sep=1pt,
  flow/.style={-{Latex[length=1.7mm]},line width=.8pt,draw=linkink},
  head/.style={font=\sffamily\bfseries,anchor=west,text=linkink},
  fine/.style={font=\sffamily\footnotesize,align=center}]
\definecolor{lift}{HTML}{A64C12}
\definecolor{wait}{HTML}{E4E9EC}
\foreach \x/\num/\titletext in {0/1/Restore and branch,57/2/Estimate success,113/3/Execute the selected motion}{
 \node[fill=linkink,text=white,circle,minimum size=4.7mm,font=\sffamily\bfseries\small] at (\x+3,0) {\num};
 \node[head] at (\x+7,0) {\titletext};
}
\foreach \x in {54,110}{\draw[black!28] (\x,2)--(\x,-32);}
\node (x) at (4,-14) {$x_0$};
\node[draw=linkink,fill=linkink!7,inner sep=3pt] (d) at (23,-14) {$x_d$};
\draw[flow] (x)--node[above=1mm]{prefix $u$} (d);
\node[anchor=west,text=linkink] (p) at (36,-9) {Plate};
\node[anchor=west,text=lift] (c) at (36,-19) {Cabinet};
\draw[flow] (d.east)--(p.west);
\draw[flow,draw=lift] (d.east)--(c.west);
\node[fine] at (25,-28) {Same policy and noise sequence\\for both instructions};
\node[fine] at (68,-8) {Prefix};
\node[fine] at (82,-8) {Plate};
\node[fine] at (99,-8) {Cabinet};
\draw[black!45] (61,-10)--(107,-10);
\foreach \y/\i in {-13/1,-19/2}{
 \node at (68,\y) {$u_{\i}$};
 \node[fill=linkink!9,minimum width=14mm,minimum height=5mm] at (82,\y) {$\hat S_p(u_{\i})$};
 \node[fill=lift!10,minimum width=14mm,minimum height=5mm] at (99,\y) {$\hat S_c(u_{\i})$};
}
\node[fine] at (84,-28) {One row per candidate motion\\Minimize the largest loss across goals};
\fill[wait] (114,-17) rectangle (129,-10);
\fill[linkink] (129,-17) rectangle (146,-10);
\fill[lift] (146,-17) rectangle (171,-10);
\node[fine] at (121.5,-13.5) {Wait};
\node[fine,text=white] at (137.5,-13.5) {Prefix};
\node[fine,text=white] at (158.5,-13.5) {Frozen VLA};
\foreach \x/\time in {114/0,129/L,146/d,171/T}{
 \draw (\x,-17)--(\x,-18);
 \node[below] at (\x,-18) {$\time$};
}
\node[fine] at (146,-7) {Goal revealed};
\draw[flow] (146,-8.4)--(146,-10);
\node[fine] at (143,-28) {Decoding takes $L$ ticks, leaving $d-L$\\ticks for the selected prefix.};
\end{tikzpicture}

%% file: tables/tab_cohorts_inner.tex
\begin{tabular}{lrrrrrrl}
\toprule
Split & Pairs & Screened & Branches & Comp. & Oracle $R$ & Shared $R$ & Role \\
\midrule
\texttt{dev} & 4 & 8/8 & 256 & 96.9\% & 0.0000 & 0.3125 & Dev calibration \\
\texttt{pilot} & 12 & 24/24 & 3{,}072 & 83.3\% & 0.0104 & 0.1458 & Oracle pilot (inconclusive) \\
\texttt{decision} & 24 & 48/48 & 4{,}608 & 97.9\% & 0.0312 & 0.2257 & Confirmatory gate (passed) \\
\texttt{train} & 36 & 72/72 & 3{,}456 & 95.1\% & n/a & n/a & Head training (sel.\ only) \\
\texttt{val} & 12 & 24/24 & 1{,}536 & 91.7\% & 0.0208 & 0.1979 & Validation \& pre-test lock \\
\texttt{test} & 20 & 40/40 & 3{,}840 & 98.1\% & 0.0333 & 0.2792 & Held-out test ($d{=}8$) \\
\texttt{delay12} & 8 & 16/16 & 1{,}024 & 100.0\% & 0.0469 & 0.4062 & Zero-shot delay ($d{=}12$) \\
\midrule
\textbf{Total} & \textbf{116} & \textbf{232/232} & \textbf{17{,}792} & n/a & n/a & n/a & 7 disjoint physical splits \\
\bottomrule
\end{tabular}

%% file: tables/tab_studies_inner.tex
\begin{tabular}{lrrl}
\toprule
Study & Scenes & Branches & Status \\
\midrule
Gate (\texttt{decision}) & 48 & 4{,}608 & Confirmatory, recollected \\
Held-out \texttt{test} & 40 & 3{,}840 & Head fixed in advance \\
Certificates on \texttt{test} & 40 & \certBranches{} & Choices fixed in advance \\
Unused bowl scenes & 48 & 6{,}912 & One primary contrast \\
Factorial layouts & 72 & 10{,}368 & Exploratory \\
OpenVLA-7B and OFT & 20 & 2{,}560 & Exploratory \\
Two OFT checkpoints & 40 & 6{,}400 & Locked \\
\quad replication & 60 & 7{,}680 & One primary contrast \\
SmolVLA and OFT & 20 & 1{,}600 & Exploratory \\
Decoding time on \texttt{test} & 40 & 7{,}680 & Exploratory \\
Lift while decoding (\texttt{val}) & 24 & 3{,}840 & Stopped by its rule \\
\bottomrule
\end{tabular}

%% file: tables/tab_main_inner.tex
\begin{tabular}{lccccccc}
\toprule
Method & Regret $\downarrow$ & Macro Succ.\ $\uparrow$ & Time (ticks) $\downarrow$ & Wrong Goal & Hold & Bonf.\ 98.3\% Gain & 2-Stage 95\% Gain \\
\midrule
\textbf{Learned Minimax (Ours)} & \textbf{0.0375} & \textbf{95.2\%} & 40.87 & 0.0000 & 0.47 & n/a & n/a \\
Learned Post.\ Mean (same $\hat{S}$) & 0.0375 & 95.2\% & 40.79 & 0.0000 & 0.47 & n/a & n/a \\
Learned Maximin (same $\hat{S}$) & 0.0333 & 95.4\% & 40.59 & 0.0000 & 0.45 & n/a & n/a \\
Single-Goal Critic (same $\hat{S}$) & 0.1083 & 91.7\% & 39.42 & 0.0042 & 0.45 & $+$0.071 [$-$0.004, $+$0.171] & $+$0.071 [$+$0.000, $+$0.154] \\
\midrule
Oracle Minimax ($n{=}6$ sel.) & 0.0333 & 95.4\% & 40.49 & 0.0000 & 0.60 & $-$0.004 [$-$0.029, $+$0.025] & $-$0.004 [$-$0.029, $+$0.025] \\
\midrule
Always Shared (primary) & 0.2792 & 83.5\% & 42.65 & 0.0021 & 0.00 & $+$0.242 [$+$0.121, $+$0.367] & $+$0.242 [$+$0.138, $+$0.342] \\
Hold & 0.2667 & 83.8\% & 43.10 & 0.0000 & 1.00 & $+$0.229 [$+$0.121, $+$0.338] & $+$0.229 [$+$0.142, $+$0.325] \\
Commit Max-Prior & 0.3333 & 81.0\% & 38.51 & 0.0167 & 0.00 & $+$0.296 [$+$0.133, $+$0.463] & $+$0.296 [$+$0.158, $+$0.438] \\
Action Agreement & 0.3583 & 79.8\% & 38.80 & 0.0167 & 0.00 & $+$0.321 [$+$0.162, $+$0.483] & $+$0.321 [$+$0.188, $+$0.462] \\
3D Geometry (privileged) & 0.3250 & 81.5\% & 38.50 & 0.0167 & 0.00 & $+$0.287 [$+$0.125, $+$0.450] & $+$0.287 [$+$0.154, $+$0.425] \\
\bottomrule
\end{tabular}

%% file: tables/tab_compute_inner.tex
\begin{tabular}{llclr}
\toprule
Selector & Inputs & Same $U$ & Work per Scene & Timing \\
\midrule
FastSpatialHead (ours) & Vision 4x4, prop., raw text & Yes & Vision + cross-attn & \fastHeldTotalMs{}\,ms (1 tick) \\
Learned Minimax & RGB, prop., text & Yes & OFT features + MLP & \seqTwoMs{} + \testHeadMs{}\,ms \\
Oracle Minimax & MuJoCo snapshots & Yes & 48 rollouts & $\sim$\oracleSeconds{}\,s \\
3D Geometry & 3D poses, AABB & Yes & Prefix geometry & n/a \\
Action Agreement & Goal chunks & Yes & Chunk distances & n/a \\
Commit Max-Prior & Goal prior & Yes & Prior maximum & n/a \\
Always Shared/Hold & Fixed prefix & Yes & Fixed selection & n/a \\
\bottomrule
\end{tabular}

%% file: tables/tab_policy_delay_inner.tex
\begin{tabular}{lcccccc}
\toprule
Selector & $L$ & $T{=}36$ & $T{=}40$ & $T{=}44$ & $T{=}48$ & $T{=}52$ \\
\midrule
\multicolumn{7}{l}{\emph{Four-prefix library, chunks precomputed (selector lag only)}} \\
Hold & 0 & 0.808 & 0.517 & 0.458 & 0.487 & 0.250 \\
Head (no lag) & 0 & 0.292 & 0.242 & 0.125 & 0.067 & 0.033 \\
Head (batched) & 7 & 0.746 & 0.492 & 0.463 & 0.438 & 0.192 \\
Height Lookup & 0 & 0.283 & 0.362 & 0.142 & 0.087 & 0.033 \\
No-Goal head & 1 & 0.329 & 0.321 & 0.246 & 0.104 & 0.037 \\
FastSpatialHead & 1 & 0.408 & 0.367 & 0.242 & 0.121 & 0.046 \\
\midrule
\multicolumn{7}{l}{\emph{Each selector is charged for the chunks that it decodes}} \\
Height Lookup & 0 or 4 & 0.442 & 0.463 & 0.404 & 0.275 & 0.071 \\
No-Goal head & 0 or 7 & 0.738 & 0.500 & 0.450 & 0.442 & 0.192 \\
\multicolumn{7}{l}{\emph{VLA-free prefixes (Hold, Shared Lift)}} \\
Height Lookup & 0 & 0.596 & 0.475 & 0.212 & 0.096 & 0.033 \\
FastSpatialHead & 1 & 0.600 & 0.479 & 0.317 & 0.129 & 0.046 \\
\bottomrule
\end{tabular}

%% file: tables/tab_ablations_inner.tex
\begin{tabular}{lcccccc}
\toprule
Variant / Transfer Setting & NLL $\downarrow$ & Brier $\downarrow$ & ECE $\downarrow$ & Rank Acc.\ $\uparrow$ & Regret $\downarrow$ & Macro $\uparrow$ \\
\midrule
\textbf{MLP Full (locked, $d{=}8, T{=}52$)} & \textbf{0.220} & \textbf{0.042} & \textbf{0.039} & \textbf{94.4\%} & \textbf{0.0375} & \textbf{95.2\%} \\
Ablation: Remove Goal Input & 0.367 & 0.102 & 0.017 & 78.2\% & 0.0333 & 95.6\% \\
Ablation: Remove Time Input & 0.360 & 0.094 & 0.162 & 93.3\% & 0.0792 & 93.3\% \\
Ablation: Remove Prefix Input & 0.384 & 0.107 & 0.034 & 50.0\% & 0.2667 & 83.8\% \\
Control: Additive Linear Head & 0.438 & 0.122 & 0.053 & 63.1\% & 0.2042 & 87.5\% \\
\midrule
Zero-Shot Paraphrase (40 test sc.) & 0.220 & 0.044 & 0.036 & 95.0\% & 0.0292 & 95.8\% \\
Zero-Shot Longer Delay ($d{=}12$, 16 sc.) & 0.244 & 0.061 & 0.099 & 96.3\% & 0.0156 & 99.2\% \\
\midrule
Reduced Library (No Shared: $B_{\mathrm{ref}}$ / $B_{\mathrm{int}}$) & n/a & n/a & n/a & n/a & 0.0375 / 0.0375 & 95.2\% \\
Omitted Goal: \texttt{cabinet} (Recall 1.00) & n/a & n/a & n/a & n/a & 0.1167 & 91.2\% \\
Omitted Goal: \texttt{plate} (Recall 0.90) & n/a & n/a & n/a & n/a & 0.4000 & 77.7\% \\
\bottomrule
\end{tabular}

%% file: tables/tab_scenes_inner.tex
\begin{tabular}{lccccc}
\toprule
 & $T{=}36$ & $T{=}40$ & $T{=}44$ & $T{=}48$ & $T{=}52$ \\
\midrule
\multicolumn{6}{l}{\emph{Chunks decoded before the decision}} \\
Hold & 0.811 & 0.424 & 0.424 & 0.486 & 0.274 \\
Always Shared & 0.752 & 0.550 & 0.618 & 0.444 & 0.339 \\
Height lookup & 0.247 & 0.325 & 0.182 & 0.056 & 0.014 \\
Locked head & 0.243 & 0.151 & 0.156 & 0.024 & 0.014 \\
Lookup minus head & $+$0.003 & $+$0.174 & $+$0.026 & $+$0.031 & $+$0.000 \\
\quad 95\% interval, lower end & $-$0.035 & $+$0.094 & $-$0.017 & $-$0.003 & $+$0.000 \\
\quad 95\% interval, upper end & $+$0.043 & $+$0.257 & $+$0.071 & $+$0.082 & $+$0.000 \\
\multicolumn{6}{l}{\emph{Chunks decoded after the decision (height rules fitted on \texttt{val})}} \\
One chunk, 4 ticks & 0.455 & 0.259 & 0.250 & 0.054 & 0.059 \\
No VLA call & 0.731 & 0.392 & 0.250 & 0.054 & 0.012 \\
\midrule
\multicolumn{6}{l}{\emph{Scored on the 8 \texttt{assessment} replicates}} \\
Best height table (hindsight) & 0.250 & 0.224 & 0.180 & 0.047 & 0.005 \\
Rollout selection & 0.234 & 0.148 & 0.070 & 0.036 & 0.016 \\
\bottomrule
\end{tabular}

%% file: tables/tab_extensions_inner.tex
\begin{tabular}{lrrrrll}
\toprule
Test & $N$ & $R$ & Oracle $R$ & Macro & Hold $\Delta R$ [95\% CI] & Shared $\Delta R$ [95\% CI] \\
\midrule
3-goal OFT & 24 & 0.383 & 0.133 & 71.1\% & $+$0.042 [$-$0.100, $+$0.175] & $+$0.133 [$+$0.008, $+$0.258] \\
Pre-grasp OFT & 16 & 0.300 & 0.163 & 80.6\% & $+$0.087 [$-$0.013, $+$0.175] & $+$0.138 [$+$0.000, $+$0.300] \\
Held-bowl 7B & 20 & 0.200 & 0.163 & 68.1\% & $+$0.250 [$+$0.138, $+$0.338] & $+$0.287 [$+$0.163, $+$0.400] \\
Held-bowl OFT & 40 & 0.025 & 0.033 & 96.0\% & n/a & n/a \\
\bottomrule
\end{tabular}

%% file: tables/tab_part2_inner.tex
\begin{tabular}{lcccc}
\toprule
 & Consensus & \multicolumn{3}{c}{Factorial \texttt{test}} \\
\cmidrule(lr){2-2}\cmidrule(lr){3-5}
Selector & \texttt{test} & All & Mid height & Crossed \\
\midrule
Hold & 0.271 & 0.190 & 0.007 & 0.257 \\
Always Shared & 0.275 & 0.215 & 0.132 & 0.264 \\
Chunk Consensus & 0.242 & 0.120 & 0.007 & 0.153 \\
Componentwise Consensus & 0.150 & 0.076 & 0.042 & 0.083 \\
Height Lookup, 2 classes (\texttt{train}) & n/a & 0.042 & 0.104 & 0.007 \\
Height Lookup, 3 classes (factorial \texttt{train}) & n/a & 0.005 & 0.007 & 0.007 \\
Regime-Label Lookup (privileged) & n/a & 0.005 & 0.007 & 0.007 \\
Locked Head & 0.054 & 0.037 & 0.049 & 0.014 \\
Retrained Head & n/a & 0.088 & 0.049 & 0.111 \\
Oracle Minimax & 0.025 & 0.014 & 0.007 & 0.014 \\
\bottomrule
\end{tabular}

%% file: tables/tab_swaps_inner.tex
\begin{tabular}{lccccc}
\toprule
Policies $A$, $B$ (scenes) & $T$ & Differ & Regret cost, $A{\to}B$ & Regret cost, $B{\to}A$ & Mean gain (pp) \\
\midrule
OpenVLA-7B, OpenVLA-OFT (20) & 52 & 60.0\% & $+$0.16 [$+$0.03, $+$0.30] & $+$0.21 [$+$0.05, $+$0.35] & $+$10.3 [$+$5.0, $+$15.0] \\
OpenVLA-OFT, SmolVLA (20) & 98 & 55.0\% & $+$0.20 [$+$0.08, $+$0.35] & $+$0.15 [$+$0.07, $+$0.24] & $+$11.0 [$+$5.2, $+$18.0] \\
OFT four-suite, goal-only (40) & 98 & 57.5\% & $+$0.17 [$+$0.03, $+$0.31] & $+$0.11 [$+$0.03, $+$0.20] & $+$8.2 [$+$4.2, $+$12.5] \\
\midrule
\textbf{Replication, unused starts (60)} & 98 & 26.7\% & $+$0.08 [$+$0.03, $+$0.13] & $+$0.04 [$-$0.01, $+$0.09] & $+$2.9 [$+$1.0, $+$5.1] \\
\quad secondary deadline & 90 & 58.3\% & $+$0.01 [$-$0.07, $+$0.10] & $+$0.12 [$+$0.04, $+$0.20] & $+$3.4 [$+$1.2, $+$5.7] \\
\bottomrule
\end{tabular}